\documentclass{article} 
\usepackage{iclr2027_conference,times}

\usepackage{amsmath,amsfonts,bm}

\def\eqref#1{equation~\ref{#1}}

\def\1{\bm{1}}

\DeclareMathAlphabet{\mathsfit}{\encodingdefault}{\sfdefault}{m}{sl}
\SetMathAlphabet{\mathsfit}{bold}{\encodingdefault}{\sfdefault}{bx}{n}

\usepackage{hyperref}
\usepackage{url}\usepackage[utf8]{inputenc} 
\usepackage[T1]{fontenc}    
\usepackage{hyperref}       
\hypersetup{hidelinks}
\usepackage{url}            
\usepackage{booktabs}       
\usepackage{amsfonts}       
\usepackage{nicefrac}       
\usepackage{microtype}      
\usepackage[table]{xcolor}    
\usepackage{amsmath}
\usepackage{amssymb}
\usepackage{bm}
\usepackage[capitalize]{cleveref}
\usepackage{amsthm}

\usepackage{algorithm}
\usepackage{algpseudocode}
\usepackage{graphicx} 
\usepackage{subcaption}
\usepackage{multirow}
\usepackage{makecell}
\usepackage{wrapfig}
\usepackage{xspace}         
\usepackage{placeins}

\title{SURCO: Survivor Compensation for Recurrent State Pruning of State Space Models}

\iclrfinalcopy
\author{Apurba Prasad Padhy\textsuperscript{1}, Fernando Camacho\textsuperscript{2} \& Saibal Mukhopadhyay\textsuperscript{1} \\
\textsuperscript{1} Georgia Institute of Technology, Atlanta, USA \\
\textsuperscript{2} Laboratory for Physical Sciences, College Park, Maryland, USA \\
\textsuperscript{1}\texttt{apadhy9@gatech.edu,saibal.mukhopadhyay@ece.gatech.edu} \\
\textsuperscript{2}\texttt{fercamacho@lps.umd.edu}
}

\begin{document}

\maketitle

\begin{abstract}
State-space language models replace a growing KV cache with a
fixed-size recurrent state, but this state can still become a substantial
inference cost at scale. Recent state-pruning methods show that the recurrent
state dimension can be reduced considerably while retaining useful model
quality, making state pruning a direct lever for reducing inference cost.
We study an orthogonal question: once a pruning mask and state budget are
fixed, can the surviving states be re-optimized to improve accuracy?
We introduce \textsc{SURCO}, a training-free framework that augments
recurrent-state pruning with survivor compensation and layer-wise state
allocation. Using the exact additive decomposition of Mamba-3 outputs,
\textsc{SURCO} constructs an output-space Gram matrix from realized state
responses, ranks pruning units by conditional necessity, and, after the
complete pruning mask is fixed, solves a closed-form least-squares problem
that reweights the surviving readouts to reconstruct the dense layer response.
The resulting scalar gains are folded into the existing readout parameters
and add no decode-time operation.
At 50\% state removal on Mamba-3 SISO/MIMO, SURCO outperforms by
2-6\% accuracy (varying model sizes) improvement from prior pruning methods. We further evaluate the complete method across Mamba-3 MIMO/SISO  and Mamba-2 on long context. When the reduced state is physically
materialized, 50\% state removal on Mamba-3 SISO-443M yields
$1.72\times$ higher batch-256 throughput and 38\% lower peak memory.
Thus, \textsc{SURCO} improves the quality retained at a fixed recurrent-state
budget without giving up the systems benefits of state pruning.
\end{abstract}

\section{Introduction}
\label{sec:introduction}

State-space models (SSMs) offer an attractive alternative to attention for
autoregressive inference: instead of retaining a KV cache that grows
with sequence length, a recurrent SSM summarizes the past in a fixed-size
state \citep{gu2024mamba,dao2024mamba2,lahoti2026mamba3}. Fixed-size, however, does not mean negligible. The commonly used state
dimension has increased eightfold, from 16 in Mamba-1 to 128 in standard
Mamba-2 configurations. With head dimension $P=64$ and expansion factor two,
the Mamba-2 recurrent state contains $256d$ elements per layer for model width
$d$, equivalent to the KV cache of 128 tokens in a conventional multi-head
Transformer of the same width \citep{chen2024stuffedmamba}. This cost is
particularly visible in at higher batch size. After 8-bit weight
quantization, Q-Mamba reports that recurrent states account for $79.6\%$ of
memory for Mamba2-2.7B at batch size 128 \citep{tianqi2025qmamba}. Similarly,
in Mamba-3 BF16 kernels, doubling the state dimension from 64 to 128 increases
reported latency by $1.43\times$ for SISO and $1.36\times$ for MIMO
\citep{lahoti2026mamba3}. Therefore, a direct
memory--latency tradeoff, not merely an architectural constant.

This has motivated a broader effort to compress SSM language models. Redundancy has been attacked at several orthogonal scales: individual weights can be sparsified, internal channels can be removed, and entire Mamba or feed-forward components can sometimes be dropped. Mamba-Shedder, for example, studies component removal at coarse granularity, while other work adapts conventional structured pruning criteria such as WANDA and Taylor-based sensitivity to SSM-based LLMs \citep{munoz2025mambashedder,ghattas2025pruning}. These approaches reduce parameters and computation, but they do not all reduce the resource that is unique to recurrent inference. Removing weights can make a model smaller; \emph{reducing the state dimension directly shrinks the working memory that must be retained for every active sequence and touched at every decode step}.

This observation has led to an othogonal state-specific pruning methods. LAST \citep{gwak2024last} uses a system-theoretic modal criterion to remove low-impact states , while AIRE-Prune \citep{padhy2026aire} scores states through long-horizon impulse-response energy; more recent work GHOST \citep{menezes2026ghost} estimates state importance from forward-pass controllability and observability statistics .Together, these works establish that pretrained SSMs contain substantial
removable recurrent capacity. Also, reducing the state dimension directly serves for high throughput and low peak memory\citep{menezes2026ghost}. This holds for Mamba-3 as well as we see later in section \ref{sec:exp_mamba3}.
We therefore take the systems motivation for state pruning as established and
focus on a complementary question: \emph{for a fixed recurrent-state budget,
how much of the pruning-induced quality loss is actually recoverable by kept states?}


\begin{wrapfigure}{r}{0.72\textwidth}
\vspace{-1.4pt}
    \centering
    \includegraphics[width=\linewidth]{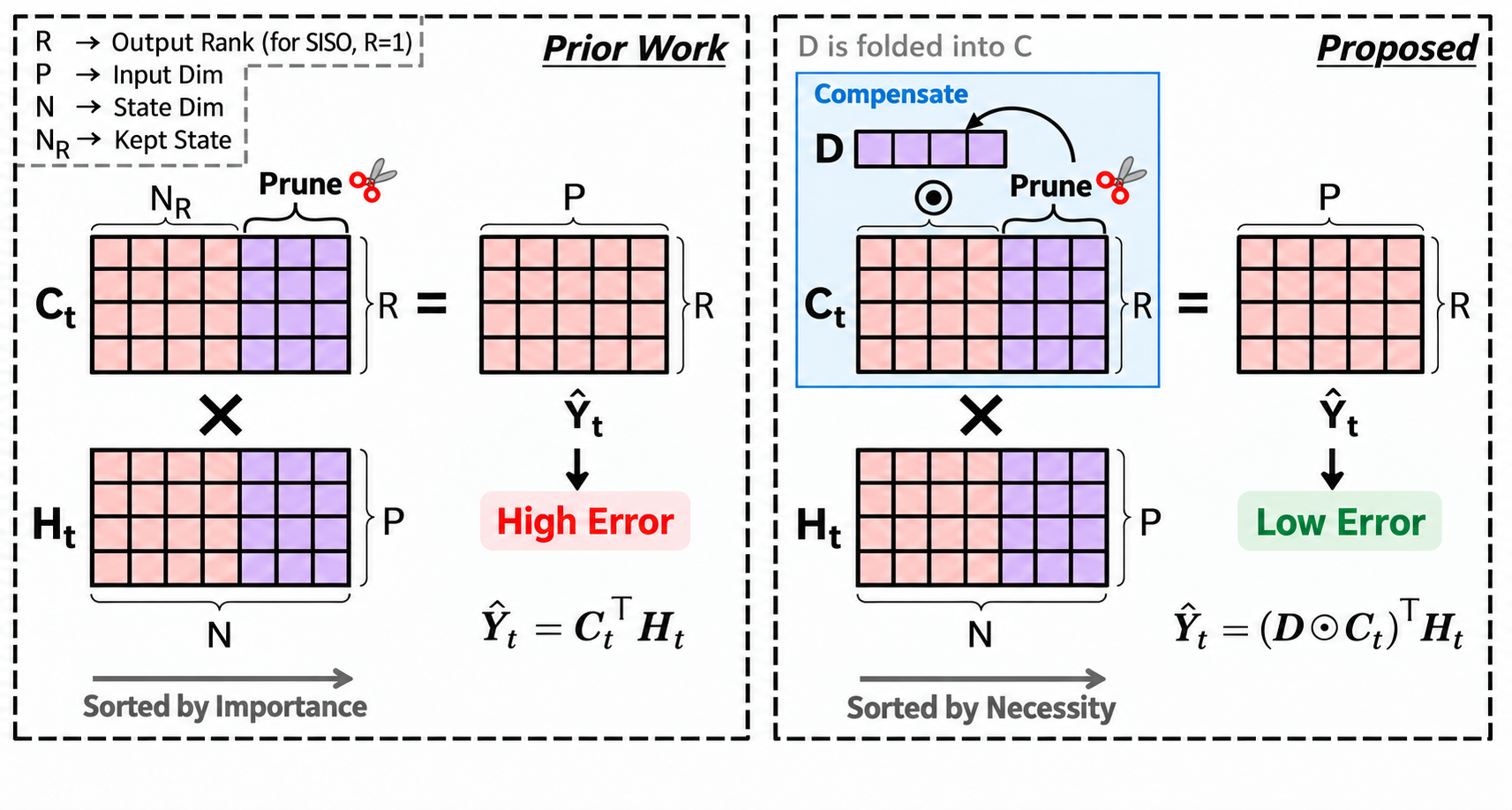}
    \caption{\textbf{State selection versus reduced-realization optimization.}
    Conventional state pruning removes low-ranked states and leaves the
    surviving states unchanged. SURCO additionally refits the surviving
    readouts so that they absorb response components that would otherwise be
    discarded.}
    \vspace{-1.4pt}
    \label{fig:surco_intro}
\end{wrapfigure}
\vspace{-1.4pt}
The dominant formulation in this literature is nevertheless a
\emph{selection} problem: assign each state an importance score, remove
low-ranked states, and inherit the surviving states unchanged. Recent
response-space analysis further shows that selective SSM outputs admit exact
per-mode decompositions and that Gram structure can expose interactions
between state contributions \citep{bhattacharya2026exactstate}. These
advances improve our ability to decide \emph{what to remove}, but leave a
complementary question largely open: \emph{after a pruning mask is fixed,
what should the surviving state realization become to improve model performance?} 

We introduce \textbf{\textsc{SURCO}}, a training-free framework that
explicitly optimizes this reduced state realization. For each Mamba-3 layer,
\textsc{SURCO} collects realized state-to-output responses on a small
calibration set and forms an output-space Gram matrix capturing both response
energy and functional overlap. Conditional necessity provides a one-shot
ranking of admissible pruning units, from which the complete removal set is
chosen for a requested state budget. Only after this pruning mask is fixed do
we perform \emph{survivor compensation}: a single closed-form least-squares
solve computes scalar readout gains that make the collective response of the
survivors best approximate that of the dense layer. These gains are folded
into the existing Mamba-3 readout parameters and introduce no additional
decode-time operation.
Within-layer replaceability does not, however, determine how much recurrent
capacity each layer should retain. We therefore treat global state-budget
allocation separately, using measured end-to-end distortion to distribute a
fixed total state budget across layers.

On Mamba-3 SISO-1.5B at 50\% state removal, we compared to LAST, AIRE-Prune, and GHOST, our method \textsc{SURCO}, outperforms average performance by 2-6\% percent. 

Our contributions are:
\begin{itemize}
    \item \textbf{Reduced-realization state pruning.}
    We formulate post-training state compression as two distinct
    problems---which recurrent states survive and how the surviving
    realization should change---and introduce closed-form scalar survivor
    compensation for selective SSMs.

    \item \textbf{Response-aware local reduction with separate global
    allocation.}
    We use realized state-to-output geometry to measure conditional necessity
    within a layer, while end-to-end distortion determines how a fixed
    recurrent-state budget is distributed across layers.

    \item \textbf{Controlled and deployable validation.}
    We isolate compensation under fixed masks from multiple independent
    selectors, evaluate across Mamba-3 SISO/MIMO and Mamba-2, and show that
    physical state compaction converts recurrent-state redundancy into lower
    serving memory and higher high-batch decode throughput.
\end{itemize}

The central implication is that state pruning should not end when a mask is
chosen: \emph{compression must optimize not only which state functions
remain, but also the realization formed by those survivors.}
\section{Background}
\label{sec:background}

\subsection{Selective SSMs and Mamba-3}
A state-space model (SSM) represents a sequence through a recurrent state rather than an explicit token cache. In its discrete form,
\begin{equation}
    \mathbf{h}_t = \overline{\mathbf{A}}_t\mathbf{h}_{t-1} + \overline{\mathbf{B}}_t\mathbf{x}_t,
    \qquad
    \mathbf{y}_t = \mathbf{C}_t^\top \mathbf{h}_t.
\end{equation}
Selective SSMs make the recurrence input dependent---in Mamba, the step size and the input/output projections are functions of the current token---allowing the model to selectively write, retain, and read information \citep{gu2024mamba}. Mamba-2 further simplifies the state transition to a scalar-times-identity form, which enables the state-space duality formulation and efficient matrix-multiplication algorithms \citep{dao2024mamba2}.

Mamba-3 retains this selective recurrent structure while introducing an exponential--trapezoidal discretization, complex/rotary state dynamics, and a multi-input multi-output (MIMO) parameterization \citep{lahoti2026mamba3}. In the equivalent rotary frame, its SISO recurrence for one head can be written as
\begin{equation}
\label{eq:mamba3-siso}
    \mathbf{H}_t
    = \alpha_t \mathbf{H}_{t-1}
    + \beta_t \overline{\mathbf{B}}_{t-1}\mathbf{x}_{t-1}^{\top}
    + \gamma_t \overline{\mathbf{B}}_t\mathbf{x}_t^{\top},
    \qquad
    \mathbf{y}_t = \mathbf{H}_t^{\top}\overline{\mathbf{C}}_t,
\end{equation}
where \(\mathbf{H}_t\in\mathbb{R}^{N\times P}\), \(\overline{\mathbf{B}}_t,\overline{\mathbf{C}}_t\in\mathbb{R}^{N}\), and \(\mathbf{x}_t,\mathbf{y}_t\in\mathbb{R}^{P}\). The trapezoidal coefficients are
\(
\alpha_t=\exp(\Delta_t A),
\beta_t=(1-\lambda_t)\Delta_t\alpha_t,
\gamma_t=\lambda_t\Delta_t
\), with data-dependent \(\lambda_t\in[0,1]\). For MIMO rank \(R\), \(\overline{\mathbf{B}}_t,\overline{\mathbf{C}}_t\in\mathbb{R}^{N\times R}\) and \(\mathbf{X}_t\in\mathbb{R}^{P\times R}\), giving
\begin{equation}
\label{eq:mamba3-mimo}
    \mathbf{H}_t
    = \alpha_t \mathbf{H}_{t-1}
    + \beta_t \overline{\mathbf{B}}_{t-1}\mathbf{X}_{t-1}^{\top}
    + \gamma_t \overline{\mathbf{B}}_t\mathbf{X}_t^{\top},
    \qquad
    \mathbf{Y}_t = \mathbf{H}_t^{\top}\overline{\mathbf{C}}_t.
\end{equation}
The persistent state remains \(N\times P\); MIMO enriches how that state is written and read rather than enlarging it. Crucially for state reduction, the readout is additive along the state axis: if \(\mathbf{h}_{t,i}^{\top}\) and \(\mathbf{c}_{t,i}^{\top}\) denote row \(i\) of \(\mathbf{H}_t\) and \(\overline{\mathbf{C}}_t\), then
\begin{equation}
\label{eq:state-additivity}
    \mathbf{Y}_t = \sum_{i=1}^{N} \mathbf{h}_{t,i}\mathbf{c}_{t,i}^{\top},
\end{equation}
with SISO recovered at \(R=1\).

\subsection{Gram matrices}
Given vectors \(\mathbf{v}_1,\ldots,\mathbf{v}_m\in\mathbb{R}^{D}\), collect them as \(\mathbf{V}=[\mathbf{v}_1,\ldots,\mathbf{v}_m]\). Their (weighted) Gram matrix under a positive-semidefinite metric \(\mathbf{Q}\succeq0\) is
\begin{equation}
\label{eq:gram-background}
    \mathbf{G}=\mathbf{V}^{\top}\mathbf{Q}\mathbf{V},
    \qquad
    G_{ij}=\langle\mathbf{v}_i,\mathbf{v}_j\rangle_{\mathbf Q}
    =\mathbf{v}_i^{\top}\mathbf{Q}\mathbf{v}_j.
\end{equation}
For \(\mathbf{Q}=\mathbf{I}\), this is the standard Gram matrix. Its diagonal contains squared norms, \(G_{ii}=\|\mathbf{v}_i\|_{\mathbf Q}^{2}\), while off-diagonal entries measure pairwise alignment. Moreover,
\begin{equation}
    \mathbf{a}^{\top}\mathbf{G}\mathbf{a}
    =\|\mathbf{V}\mathbf{a}\|_{\mathbf Q}^{2}\ge0,
\end{equation}
so \(\mathbf{G}\) is positive semidefinite and compactly represents the geometry of the vector set. In our method, the vectors will be realized state-to-output contributions, so the Gram matrix records both their individual energy and their functional overlap.

\newpage
\section{Method: Conditional State Reduction}
\label{sec:method}

\begin{figure}[t]
    \centering
    \includegraphics[width=\linewidth]{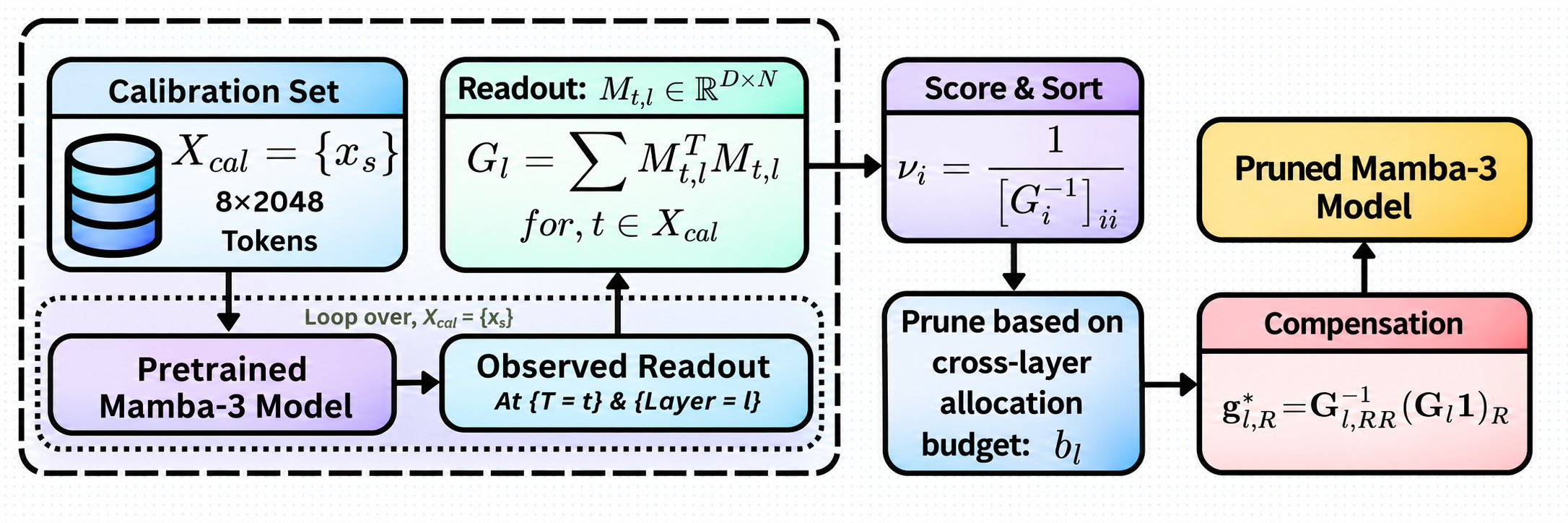}
    \caption{\textbf{SURCO framework overview.}
    }
    \label{fig:surco_method}
    \vspace{-10.0pt}
\end{figure}

We formulate post-training recurrent-state compression as a reduced-realization
problem. A pruning mask determines \emph{which} state functions remain; SURCO
additionally optimizes \emph{how} the surviving functions realize the original
layer response. The method has three stages (Figure~\ref{fig:surco_method}):
(i) estimate a response geometry from a small calibration set and rank admissible
pruning units within each layer, (ii) choose the removal set required by a given
state budget and compensate the resulting survivor set once, and (iii) allocate a
fixed global state-removal budget across layers using end-to-end predictive
distortion. No gradients or parameter
fine-tuning are used.

\subsection{Calibration response geometry}
\label{sec:method_response}

\paragraph{Mamba-3 readout and pruning units.}
We use the Mamba-3 notation from Section~\ref{sec:background}: tensors are
bold and scalars are unbolded. For one head at layer $\ell$, the recurrent
state is $\mathbf H_{\ell,t}\in\mathbb R^{N\times P}$ and, for MIMO rank
$R$, the readout is $\mathbf C_{\ell,t}\in\mathbb R^{N\times R}$. The
background writes the output in the Mamba-3 layout as
$\mathbf Y_{\ell,t}=\mathbf H_{\ell,t}^{\top}\mathbf C_{\ell,t}$.
Equivalently, writing the same readout in the conventional SSM order gives:
\vspace{-10.0pt}
\begin{equation}
    \mathbf Y_{\ell,t}^{\top}
    = \mathbf C_{\ell,t}^{\top}\mathbf H_{\ell,t}
    = \sum_{i=1}^{N}
      \mathbf c_{\ell,t,i}\mathbf h_{\ell,t,i}^{\top},
    \label{eq:state_additive_readout}
\end{equation}
where $\mathbf c_{\ell,t,i}^{\top}\in\mathbb R^{1\times R}$ and
$\mathbf h_{\ell,t,i}^{\top}\in\mathbb R^{1\times P}$ are row $i$ of
$\mathbf C_{\ell,t}$ and $\mathbf H_{\ell,t}$, respectively. Thus each state
coordinate contributes an $R\times P$ rank-one term, and SISO is the special
case $R=1$. All derivations below therefore apply to SISO and MIMO without a
separate case analysis.

For a non-rotary state, one pruning unit is one state coordinate. For the
rotary part of Mamba-3, the two real coordinates implementing a complex mode
form one indivisible unit and are retained or removed together. Let
$\mathcal U_\ell$ be the resulting set of $m_\ell$ pruning units. The readout
contribution of a unit $u\in\mathcal U_\ell$ is the sum of the terms in
\eqref{eq:state_additive_readout} for $i\in u$.

\paragraph{How the calibration set is used.}
Let $\mathcal X_{\mathrm{cal}}=\{\mathbf x^{(s)}\}_{s=1}^{S}$ be a small
set of calibration sequences; its exact size is specified in
Section~\ref{sec:exp_calibration}. We run the frozen dense model on these sequences
under teacher forcing. For every calibration sequence $s$, token position $t$,
and SSM layer $\ell$, we record the contribution of each pruning unit at the
monitoring point \emph{after the layer output projection}. Conditioned on a
fixed token, the Mamba-3 gate/rank-reduction coefficients and output projection
are fixed, so this path is linear in the additive SSM readout. Consequently,
the projected per-unit contributions still sum exactly to the dense
state-dependent layer response.

Denote the observed post-projection contribution of unit $u$ by
$\mathbf m_{\ell,t,u}^{(s)}\in\mathbb R^{D}$ and collect the $m_\ell$ unit
responses at that calibration position as
\begin{equation}
    \mathbf M_{\ell,t}^{(s)}
    = \big[\mathbf m_{\ell,t,1}^{(s)}\;\cdots\;
            \mathbf m_{\ell,t,m_\ell}^{(s)}\big]
      \in\mathbb R^{D\times m_\ell},
    \qquad
    \mathbf y_{\ell,t}^{(s)}
    = \mathbf M_{\ell,t}^{(s)}\mathbf 1.
    \label{eq:calibration_response_matrix}
\end{equation}
Here $D$ is the monitored layer-output dimension. We then accumulate the
per-layer Gram matrix
\begin{equation}
    \mathbf G_\ell
    = \sum_{s=1}^{S}\sum_{t}
      \big(\mathbf M_{\ell,t}^{(s)}\big)^{\top}
      \mathbf M_{\ell,t}^{(s)}.
    \label{eq:functional_gram}
\end{equation}
This is exactly the Gram matrix obtained by concatenating each unit's observed
response over calibration sequences, tokens, heads, and output coordinates.
Because the responses are recorded after the output projection, the geometry
in \eqref{eq:functional_gram} is already the reconstruction geometry used by
SURCO; no additional metric $\mathbf Q$ is required. The diagonal
$G_{\ell,uu}$ measures the realized output energy of unit $u$, while
$G_{\ell,uv}$ measures functional overlap between units $u$ and $v$.

\subsection{Conditional necessity and within-layer selection}
\label{sec:method_score}

Energy alone measures how strongly a unit appears in the dense realization,
but not whether its function is needed once the other unit responses are taken
into account. For each admissible pruning unit $u\in\mathcal U_\ell$, consider
representing its calibration response using all other units. The minimum
residual energy is
\vspace{-7.0pt}
\begin{equation}
    \nu_{\ell,u}
    = G_{\ell,uu}
      - \mathbf G_{\ell,u,-u}
        \mathbf G_{\ell,-u,-u}^{-1}
        \mathbf G_{\ell,-u,u}
    = \frac{1}{(\mathbf G_\ell^{-1})_{uu}},
    \label{eq:conditional_necessity}
\end{equation}
where the second equality holds when $\mathbf G_\ell$ is nonsingular. We call
$\nu_{\ell,u}$ the \emph{conditional necessity} of unit $u$: it is the
squared norm of the component of its realized response outside the span of the
other unit responses. Hence a unit can have large response energy but low
necessity when its function is largely reproducible by the remaining units. A
step-by-step Schur-complement derivation is given in
Appendix~\ref{app:surco_derivations}.

\paragraph{Normalization across pruning-unit sizes.}
A non-rotary unit contains one physical state coordinate, whereas a rotary unit
contains the two real coordinates of one complex mode. Because the rotary pair
is scored through its \emph{joint} readout contribution and one pruning decision
removes two physical coordinates, while a non-rotary decision removes one, we
normalize the score by the physical cost of the unit. We therefore rank by
conditional necessity per removed physical state coordinate,
\begin{equation}
    s_{\ell,u}=\frac{\nu_{\ell,u}}{c_u},
    \qquad
    c_u=|u|=\begin{cases}
    1, & \text{non-rotary coordinate},\\
    2, & \text{rotary pair}.
    \end{cases}
    \label{eq:normalized_score}
\end{equation}
Thus a rotary unit is divided by two for ranking, not split into two independent
candidates: both coordinates always receive the same unit score and are kept or
removed together. This normalization makes the ordering comparable in terms of
estimated distortion per removed physical state coordinate.

\paragraph{Budgeted set selection.}
For a requested layer budget $b_\ell$ measured in physical recurrent-state
coordinates, we sort the units once in ascending order of $s_{\ell,u}$ and take
the lowest-scoring units until their cumulative physical-coordinate cost reaches
$b_\ell$. Denoting this removal set by
$\mathcal P_\ell(b_\ell)\subseteq\mathcal U_\ell$, we therefore require
$\sum_{u\in\mathcal P_\ell(b_\ell)}c_u=b_\ell$ and consider only
attainable budgets under the indivisible rotary pairs. The
survivor set is then
$\mathcal R_\ell(b_\ell)=\mathcal U_\ell\setminus\mathcal P_\ell(b_\ell)$.
The ranking determines the complete pruning mask for the requested budget, and
survivor compensation is solved once for that final mask. In implementation,
the Gram solves used to compute conditional necessity are stabilized with a
scale-normalized ridge term, replacing the relevant Gram block by
$\mathbf G+\lambda\mathbf I$ where $\lambda$ is very small just for numerical stability; \eqref{eq:conditional_necessity} states the
underlying unregularized quantity.

\subsection{Survivor compensation}
\label{sec:method_compensation}

The budgeted selection step fixes the complete pruning mask and therefore the
response subspace retained by the layer. We then compensate the survivors once
for this final mask. For a fixed survivor set $\mathcal R$, define the
calibration reconstruction objective
\begin{equation}
    \mathcal L_\ell(\mathcal R,\mathbf g)
    = \frac{1}{2}\sum_{s=1}^{S}\sum_t
      \left\|
        \mathbf M_{\ell,t}^{(s)}\mathbf 1
        - \mathbf M_{\ell,t,\mathcal R}^{(s)}\mathbf g
      \right\|_2^2.
    \label{eq:reduced_objective}
\end{equation}
Minimizing \eqref{eq:reduced_objective} gives
\begin{equation}
    \boxed{
    \mathbf g_{\ell,\mathcal R}^{\star}
    = \mathbf G_{\ell,\mathcal R\mathcal R}^{-1}
      (\mathbf G_\ell\mathbf 1)_{\mathcal R}}
    \label{eq:comp_solution}
\end{equation}
for the unregularized problem. This is the Euclidean projection of the dense
post-projection calibration response onto the span of the surviving unit
responses. Plain pruning is the feasible choice $\mathbf g=\mathbf 1$;
therefore the optimum in \eqref{eq:comp_solution} cannot increase the
calibration reconstruction error for a fixed mask. The normal-equation proof
and the corresponding fixed-mask dominance statement are provided in
Appendix~\ref{app:surco_derivations}. The implementation again adds only the
small ridge term used to stabilize the solve.

\paragraph{Zero-overhead deployment.}
The compensation coefficient is one scalar $g_u$ per pruning unit. Under the
MIMO readout convention in \eqref{eq:state_additive_readout}, for every
coordinate $i\in u$,
\begin{equation}
    g_u\,\mathbf c_{\ell,t,i}\mathbf h_{\ell,t,i}^{\top}
    = (g_u\mathbf c_{\ell,t,i})\mathbf h_{\ell,t,i}^{\top}.
    \label{eq:gain_fold}
\end{equation}
Thus the same operation applies for every MIMO rank $R$, with SISO recovered at
$R=1$. In Mamba-3, the dynamic $\mathbf C_t$ readout is normalized at the
original full state width before the surviving coordinates are gathered. We
therefore apply $g_u$ after this full-width normalization and fold it into the
existing $C$ readout scale and bias for every $i\in u$:
\begin{equation}
    \boldsymbol\gamma'_i=g_u\boldsymbol\gamma_i,
    \qquad
    \mathbf b'_{C,i}=g_u\mathbf b_{C,i}.
    \label{eq:deployment_fold}
\end{equation}
The full-width normalization statistics are unchanged, and no separate gain
kernel or decode-time elementwise operation is introduced. For a rotary pair,
the same scalar multiplies both real coordinates, i.e., $g_u\mathbf I_2$, and
therefore commutes with the corresponding $2\times2$ rotation.

\subsection{Across-layer state-budget allocation}
\label{sec:allocation}

The within-layer criterion in Section~\ref{sec:method_score} measures
replaceability among responses inside one layer. Its numerical scale is not a
reliable measure of how much an error at that layer changes the final model
prediction. We therefore separate \emph{local reduction}, determined by the
response geometry above, from \emph{global allocation}, determined by
end-to-end predictive distortion.

Let $\mathcal M$ be the dense model and $\mathcal M_{\ell,b}$ the model formed
by reducing only layer $\ell$ by $b$ physical state coordinates using the
normalized ranking in \eqref{eq:normalized_score}, selecting the corresponding
removal set, and then compensating its final survivor set; every other layer is
left dense. We reuse the same teacher-forced calibration sequences and compare
the dense and reduced vocabulary distributions at identical token positions,
\(
\mathbf p_t=\operatorname{softmax}(\mathbf o_t^{\mathcal M})
\)
and
\(
\mathbf q_t^{(\ell,b)}
=\operatorname{softmax}(\mathbf o_t^{\mathcal M_{\ell,b}})
\).
For the set $\mathcal T_{\mathrm{cal}}$ of evaluated calibration positions,
we define
\begin{equation}
    D_\ell(b)
    = \frac{1}{|\mathcal T_{\mathrm{cal}}|}
       \sum_{t\in\mathcal T_{\mathrm{cal}}}
       D_{\mathrm{KL}}\!\left(
       \mathbf p_t\,\|\,\mathbf q_t^{(\ell,b)}\right),\\[-2pt]
    D_{\mathrm{KL}}(\mathbf p\|\mathbf q)
    = \sum_v p_v\log\frac{p_v}{q_v}.
    \label{eq:layer_kl}
\end{equation}
Thus $D_\ell(0)=0$, and larger values indicate that reducing layer $\ell$ has
a larger effect on the dense model's predictive distribution. We evaluate
$D_\ell(b)$ only at budgets feasible under the pruning units above. If
$\delta_\ell$ is the next feasible removal increment, its measured marginal
cost is $d_{\ell,b}=D_\ell(b+\delta_\ell)-D_\ell(b)$.

For a global removal budget $B$, the layerwise distortion curves define the
allocation surrogate
\begin{equation}
    \min_{\{b_\ell\}}
    \sum_{\ell=1}^{L}D_\ell(b_\ell)
    \qquad \text{s.t.}\qquad
    \sum_{\ell=1}^{L}b_\ell=B.
    \label{eq:global_allocation}
\end{equation}
We approximately solve \eqref{eq:global_allocation} by greedy water filling:
starting from the dense model, assign the next feasible removal increment to
the layer with the smallest measured $d_{\ell,b}$ and continue until budget
$B$ is exhausted. Layers with little effect on the predictive distribution
therefore surrender more recurrent capacity, while KL-sensitive layers retain
more. The additive objective in \eqref{eq:global_allocation} is used only as an
allocation surrogate---single-layer distortions need not add when many layers
are reduced simultaneously---so the final jointly pruned model is always
evaluated end-to-end.

Overall, SURCO uses the calibration set only to estimate response geometry,
rank budgeted pruning units, solve one closed-form compensation problem for each
final mask considered, and measure layerwise allocation costs. No downstream
evaluation task is used for calibration, and no gradients or fine-tuning are
required. The offline computation is dominated by the calibration rollout and
small $m_\ell\times m_\ell$ Gram solves; after materialization, inference uses
only the physically reduced recurrent state.
\section{Experiments}
\label{sec:experiments}

We evaluate \textsc{SURCO} along four axes: end-to-end quality across the
Mamba-3 model family, retrieval under recurrent-state compression,
cross-architecture transfer to Mamba-2, and decode efficiency after physical
state compaction. We then isolate survivor compensation by applying it to fixed
masks produced by several independent pruning methods.

\vspace{-4.0pt}
\subsection{Experimental setup}
\label{sec:exp_setup}
\begin{wrapfigure}{r}{0.5\textwidth}
    \centering
    \vspace{-35.0pt}
    \includegraphics[width=\linewidth]{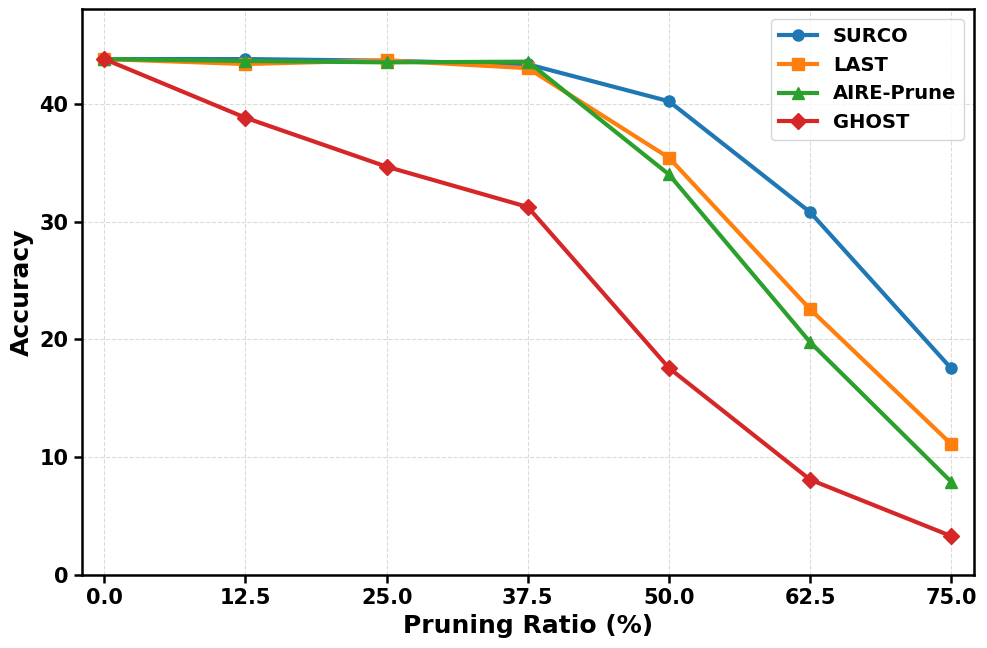}
    \caption{\textbf{Pruning Sweep:}
    Mamba-3 SISO 443M - LAMBADA Accuracy}
    
    \label{fig:pruning_sweep}
\end{wrapfigure}

\paragraph{Models and baselines.}
We evaluate the released Mamba-3 SISO/MIMO checkpoints at 443M, and
1.5B parameters \citep{lahoti2026mamba3}. Retrieval is evaluated at 1.5B, following the scale used for retrieval in
Mamba-3. To test generality beyond Mamba-3, we additionally evaluate
Mamba-2-780M \citep{dao2024mamba2}. We compare against Random, LAST, AIRE-Prune, and
GHOST \citep{gwak2024last,padhy2026aire,menezes2026ghost}. Each baseline is
reproduced with its own published score and allocation rule. All methods are one-shot and training-free. Full Mamba-3 models accuracy and PPL are shown for reference.

\paragraph{Evaluation.}
We use the complete language-model suite reported for Mamba-3
\citep{lahoti2026mamba3}: FineWeb-Edu perplexity, LAMBADA perplexity and
accuracy, HellaSwag, PIQA, ARC-Easy, ARC-Challenge, WinoGrande, and
OpenBookQA. For retrieval, we use the same benchmark families as Mamba-3:
SWDE, SQuAD, FDA, TriviaQA, Natural Questions, and DROP, together with
NIAH-Single-1/2/3. We report every task in the main tables rather than only an
aggregate score. Our retrieval evaluation uses cloze-formatted real-world tasks
and evaluates NIAH at 1K, 2K, and 4K contexts. No downstream task is used for
calibration.

\subsection{Calibration}
\label{sec:exp_calibration}

All methods use the same FineWeb-Edu calibration sample: eight sequences, or
16,384 tokens in total. Statistics for all methods are obtained from one shared
recurrent rollout per layer. Held-out FineWeb-Edu evaluation is disjoint from
calibration, and the same frozen pruned model is subsequently evaluated on every
downstream and retrieval task. For Mamba-3, $d_{\mathrm{state}}=128$ contains
32 rotary pairs and 64 non-rotary coordinates; rotary pairs are pruned as
indivisible two-coordinate units. Pruning ratios therefore always denote the
fraction of \emph{physical recurrent-state coordinates} removed.

\subsection{Main results}
\label{sec:exp_mamba3}

\paragraph{Language modeling across scale, Mamba-3.}
Table~\ref{tab:m3_lm_full} follows the language-model evaluation format of
Mamba-3 \citep{lahoti2026mamba3} and reports the complete benchmark lm-suite at
a single, challenging operating point: 50\% recurrent-state removal. This keeps
the comparison focused on the regime in which the pruning methods meaningfully
separate. Across the nominal Mamba-3 SISO/MIMO scales (440M and 1.5B), \textsc{SURCO} gives the strongest pruned-model average. It is also consistently among the strongest methods in FineWeb-Edu and LAMBADA perplexity. The result is therefore stable across scale rather than being driven by one checkpoint. Also, SURCO outperforms prior work with a bigger margin on MIMO compared to SISO, making it effective method for Mamba-3. Results on Mamba-3 SISO/MIMO 187M and 888M is in Appendix \ref{app:full_mamba3}.
\begin{table}[t]
\centering
\footnotesize
\setlength{\tabcolsep}{4.0pt}
\renewcommand{\arraystretch}{1.03}

\caption{\textbf{Downstream language modeling for Mamba-3 SISO/MIMO at 50\% state removal.}
Among pruned models, best results are \textbf{bolded} and second best are
\underline{underlined}.}

\label{tab:m3_lm_full}

\begin{tabular}{@{}c| l| rrrrrrrrr|r@{}}
\toprule

\multicolumn{2}{c}{\textbf{Mamba-3}} &
\multicolumn{1}{c}{FW-Edu} &
\multicolumn{2}{c}{LAMBADA} &
\multicolumn{1}{c}{HellaS.} &
\multicolumn{1}{c}{PIQA} &
\multicolumn{1}{c}{ARC-E} &
\multicolumn{1}{c}{ARC-C} &
\multicolumn{1}{c}{WinoGr.} &
\multicolumn{1}{c}{OBQA} &
\multicolumn{1}{c}{Avg.} \\

\cmidrule(lr){1-2}
\cmidrule(lr){3-3}
\cmidrule(lr){4-5}
\cmidrule(lr){6-6}
\cmidrule(lr){7-7}
\cmidrule(lr){8-8}
\cmidrule(lr){9-9}
\cmidrule(lr){10-10}
\cmidrule(lr){11-11}
\cmidrule(lr){12-12}

Size & Method &
ppl$\downarrow$ &
ppl$\downarrow$ & acc$\uparrow$ &
acc$_n$$\uparrow$ &
acc$\uparrow$ &
acc$\uparrow$ &
acc$_n$$\uparrow$ &
acc$\uparrow$ &
acc$\uparrow$ &
acc$\uparrow$ \\

\midrule








\rowcolor{gray!15} \cellcolor{white}\multirow{6}{*}{\rotatebox[origin=c]{90}{\textbf{SISO - 440M}}} & Full
& 13.57 & 9.56 & 43.3 & 49.9 & 70.3 & 68.9 & 35.8 & 55.7 & 26.2 & 50.02 \\
\cmidrule(lr){2-12}

& Random
& 87.17 & 259.62 & 6.2 & 37.5 & 61.6 & 49.5 & 26.8 & 51.5 & 17.6 & 35.90 \\

& LAST
& 15.89 & \underline{14.55} & \underline{35.4}
& 48.3 & \textbf{69.8} & \textbf{68.1}
& 33.8 & 54.5 & \underline{26.0} & \underline{47.99} \\

& AIRE-Prune
& \underline{15.31} & 15.16 & 33.8
& \underline{49.3} & \underline{69.5} & 66.0
& 32.8 & 54.7 & \textbf{27.2} & 47.62 \\

& GHOST
& 18.45 & 49.17 & 17.6
& 47.7 & 69.1 & \underline{67.0}
& \textbf{34.8} & \underline{55.0} & 24.2 & 45.05 \\

\rowcolor{blue!8} \cellcolor{white}& \textbf{SURCO}
& \textbf{14.32} & \textbf{11.15} & \textbf{40.3}
& \textbf{49.6} & 69.2 & \underline{67.0}
& \underline{34.1} & \textbf{56.2} & \textbf{27.2}
& \textbf{49.09} \\

\midrule








\rowcolor{gray!15} \cellcolor{white}\multirow{6}{*}{\rotatebox[origin=c]{90}{\textbf{SISO - 1.5B}}} & Full
& 11.09 & 6.96 & 48.0 & 55.7 & 73.9 & 76.5 & 42.8 & 61.0 & 29.0 & 55.28 \\
\cmidrule(lr){2-12}

& Random
& 19.17 & 36.06 & 18.5 & 48.9 & 70.8 & 69.3 & 32.1 & 52.5 & 22.0 & 44.71 \\

& LAST
& \underline{12.26} & 10.87 & \underline{38.1}
& 53.5 & 73.6 & 73.7 & 38.8
& \underline{57.5} & \underline{28.2} & 51.91 \\

& AIRE-Prune
& 12.38 & \underline{10.83} & \underline{38.1}
& \underline{54.1} & \textbf{74.1} & \underline{74.2}
& \underline{39.8} & 56.7 & 27.8
& \underline{52.12} \\

& GHOST
& 13.05 & 23.72 & 24.1
& 53.1 & \underline{73.8} & \textbf{76.1}
& \textbf{42.1} & 56.0 & \underline{28.2} & 50.50 \\

\rowcolor{blue!8} \cellcolor{white}& \textbf{SURCO}
& \textbf{11.73} & \textbf{9.37} & \textbf{42.5}
& \textbf{55.0} & 73.3 & 73.3
& \textbf{42.1} & \textbf{59.4} & \textbf{29.8}
& \textbf{53.65} \\

\midrule
\midrule

\multirow{6}{*}{\rotatebox[origin=c]{90}{\textbf{MIMO - 440M}}}

& \cellcolor{gray!15} Full
& \cellcolor{gray!15} 13.64
& \cellcolor{gray!15} 9.04
& \cellcolor{gray!15} 44.7
& \cellcolor{gray!15} 50.5
& \cellcolor{gray!15} 70.6
& \cellcolor{gray!15} 70.2
& \cellcolor{gray!15} 40.1
& \cellcolor{gray!15} 57.1
& \cellcolor{gray!15} 24.6
& \cellcolor{gray!15} 51.11 \\

\cmidrule(lr){2-12}

& Random
& 30.25 & 74.95 & 16.4
& 43.5 & 65.1 & 57.2
& 28.4 & 51.2 & 17.4 & 40.41 \\

& LAST
& 32.80 & 51.86 & 21.0
& 44.3 & 65.8 & 58.6
& 29.4 & 51.4
& \underline{21.4} & 41.70 \\

& AIRE-Prune
& 34.70 & 64.69 & 18.3
& 44.7 & 66.2 & 58.1
& \underline{30.4} & 52.6
& \underline{21.4} & 41.68 \\

& GHOST
& \underline{25.34} & \underline{40.90} & \underline{22.6}
& \underline{45.7} & \underline{67.4} & \underline{61.4}
& 28.8 & \underline{53.4}
& 21.0 & \underline{42.90} \\

& \cellcolor{blue!8}\textbf{SURCO}
& \cellcolor{blue!8}\textbf{15.02}
& \cellcolor{blue!8}\textbf{10.79}
& \cellcolor{blue!8}\textbf{42.0}
& \cellcolor{blue!8}\textbf{50.7}
& \cellcolor{blue!8}\textbf{69.1}
& \cellcolor{blue!8}\textbf{67.9}
& \cellcolor{blue!8}\textbf{34.8}
& \cellcolor{blue!8}\textbf{53.9}
& \cellcolor{blue!8}\textbf{25.0}
& \cellcolor{blue!8}\textbf{49.05} \\

\midrule

\multirow{6}{*}{\rotatebox[origin=c]{90}{\textbf{MIMO - 1.5B}}}

& \cellcolor{gray!15} Full
& \cellcolor{gray!15} 10.83
& \cellcolor{gray!15} 6.79
& \cellcolor{gray!15} 50.4
& \cellcolor{gray!15} 57.1
& \cellcolor{gray!15} 74.0
& \cellcolor{gray!15} 75.8
& \cellcolor{gray!15} 40.5
& \cellcolor{gray!15} 60.9
& \cellcolor{gray!15} 30.6
& \cellcolor{gray!15} 55.61 \\

\cmidrule(lr){2-12}

& Random
& 18.68 & 41.32 & 20.4
& 48.7 & 69.7 & 66.7
& 31.4 & 53.6 & 22.6 & 45.41 \\

& LAST
& 15.71 & 32.48 & 24.3
& 52.4 & 71.3 & 73.9
& 37.1 & 56.8
& \underline{29.0} & 49.26 \\

& AIRE-Prune
& 15.67 & 34.17 & 23.5
& \underline{52.5} & 71.2 & 73.3
& 35.8 & \underline{57.1}
& \underline{29.0} & 48.93 \\

& GHOST
& \underline{13.99} & \underline{29.40} & \underline{25.3}
& 52.3 & \underline{72.0} & \underline{74.2}
& \underline{37.5} & 56.0
& \underline{29.6} & \underline{49.56} \\

& \cellcolor{blue!8}\textbf{SURCO}
& \cellcolor{blue!8}\textbf{11.47}
& \cellcolor{blue!8}\textbf{8.26}
& \cellcolor{blue!8}\textbf{45.8}
& \cellcolor{blue!8}\textbf{56.2}
& \cellcolor{blue!8}\textbf{73.7}
& \cellcolor{blue!8}\textbf{76.0}
& \cellcolor{blue!8}\textbf{42.5}
& \cellcolor{blue!8}\textbf{59.9}
& \cellcolor{blue!8}\textbf{31.6}
& \cellcolor{blue!8}\textbf{55.08} \\

\bottomrule
\end{tabular}
\end{table}

\paragraph{Retrieval at 1.5B, Mamba-3.}
Following the Mamba-3 retrieval evaluation, Table~\ref{tab:m3_retrieval}
reports both the six real-world retrieval datasets and the complete NIAH grid.
We use 37.5\% state removal, for which the full retrieval comparison is
available for every baseline. The contrast with the language-model suite is pronounced. At the matched 37.5\% budget, \textsc{SURCO} is best on all real-world retrieval datasets and on every nontrivial NIAH cell in the table. This shows SURCO is effective on long context unlike prior methods (LAST, AIRE-Prune and GHOST).
\newpage
\begin{wrapfigure}{r}{0.4\textwidth}
    \centering
    \vspace{-5.0pt}
    \includegraphics[width=\linewidth]{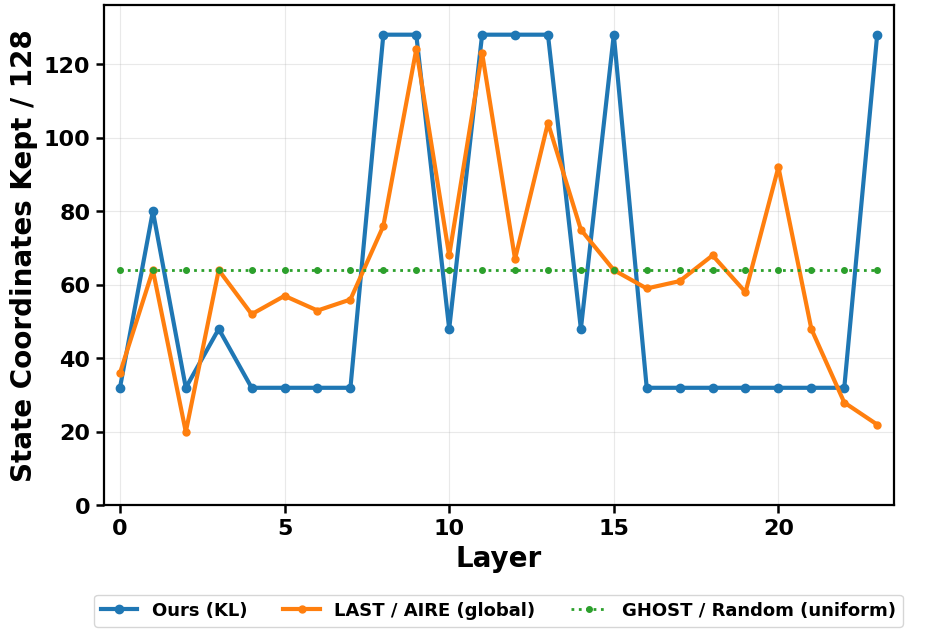}
    \caption{\textbf{Layer Allocation:}
    Mamba-3 SISO 1.5B at 50\% state pruning budget }
    \label{fig:layer_alloc}
\end{wrapfigure}
\paragraph{Depth-wise pruning trajectory} Interestingly, SURCO exhibits a structured depth-wise pruning trajectory as we sweep pruning ratio: it prunes later layers first(25\%), then increasingly shifts pruning toward earlier layers (37.5\%), while the middle layers are preserved until more pruning regime (50\%) fig.\ref{fig:layer_alloc}. (More details, Appendix~\ref{sec:allocation_shape}, Fig.~\ref{fig:allocation_shape}).

\begin{table}[t]
\centering
\scriptsize
\setlength{\tabcolsep}{4.35pt}
\renewcommand{\arraystretch}{1.02}
\caption{\textbf{Retrieval at 37.5\% state removal on Mamba-3 SISO-1.5B.}
Dense Mamba-3 is shown for reference. Best pruned results are \textbf{bolded},
and second best are \underline{underlined}.}
\label{tab:m3_retrieval}
\begin{tabular}{@{}l|rrrrrr|rrr|rrr|rrr@{}}
\toprule
Model (1.5B) &
SWDE & SQuAD & FDA & TQA & NQ & DROP &
\multicolumn{3}{c}{NIAH-Single-1} &
\multicolumn{3}{c}{NIAH-Single-2} &
\multicolumn{3}{c}{NIAH-Single-3} \\
\cmidrule(lr){2-7}\cmidrule(lr){8-10}\cmidrule(lr){11-13}\cmidrule(lr){14-16}
Context length & & & & & & &
1024 & 2048 & 4096 & 1024 & 2048 & 4096 & 1024 & 2048 & 4096 \\
\midrule
\rowcolor{gray!15} Full & 40.2 & 40.2 & 11.0 & 25.2 & 14.0 & 30.5 & 100.0 & 99.3 & 43.3 & 99.3 & 80.7 & 33.3 & 82.0 & 54.7 & 15.3 \\
LAST & \underline{26.8} & \underline{38.2} & 9.0 & \underline{24.5} & 11.5 & 27.3 & \underline{20.0} & \underline{2.7} & 0.0 & \underline{98.0} & \underline{64.7} & \underline{15.3} & \underline{57.3} & \underline{31.3} & \underline{6.0} \\
AIRE-Prune & 24.5 & {37.0} & \underline{9.2} & 24.0 & \underline{11.8} & \underline{27.5} & 3.3 & 0.0 & 0.0 & 97.3 & 60.7 & 14.0 & \underline{57.3} & 30.0 & \underline{6.0} \\
GHOST & 20.2 & 27.3 & 5.5 & \underline{24.5} & 11.2 & 25.8 & 0.0 & 0.0 & 0.0 & 66.0 & 19.3 & 2.0 & 12.0 & 1.3 & 0.0 \\
\rowcolor{blue!8} \textbf{SURCO} & \textbf{37.0} & \textbf{37.8} & \textbf{13.0} & \textbf{27.3} & \textbf{12.8} & \textbf{28.2} & \textbf{64.0} & \textbf{10.7} & 0.0 & \textbf{99.3} & \textbf{66.7} & \textbf{21.3} & \textbf{77.3} & \textbf{44.0} & \textbf{12.7} \\
\bottomrule
\end{tabular}
\end{table}

\paragraph{Generalization to Mamba-2}
\label{sec:exp_mamba2}

Table~\ref{tab:m2_full} applies the same evaluation suite to Mamba-2-780M.
\textsc{SURCO} remains effective despite the architectural change at 50\%, \textsc{SURCO} retains 50.40,
compared with 48.16 for GHOST and 47.4 for LAST/AIRE-Prune. Additional Results on Mamba-2 780M 25\% pruning ratio is in Appendix \ref{app:full_mamba3}.
\begin{table}[t]
\centering
\footnotesize
\setlength{\tabcolsep}{4.0pt}
\renewcommand{\arraystretch}{1.04}

\caption{\textbf{Generalization to Mamba-2-780M.}
Among pruned models within each pruning
budget, best results are \textbf{bolded} and second best are
\underline{underlined}.}
\label{tab:m2_full}

\begin{tabular}{@{}c l rrrrrrrrrr@{}}
\toprule

\multicolumn{2}{c}{\textbf{Mamba-2-780M}} &
\multicolumn{1}{c}{FW-Edu} &
\multicolumn{2}{c}{LAMBADA} &
\multicolumn{1}{c}{HellaS.} &
\multicolumn{1}{c}{PIQA} &
\multicolumn{1}{c}{ARC-E} &
\multicolumn{1}{c}{ARC-C} &
\multicolumn{1}{c}{WinoGr.} &
\multicolumn{1}{c}{OBQA} &
\multicolumn{1}{c}{Avg.} \\

\cmidrule(lr){1-2}
\cmidrule(lr){3-3}
\cmidrule(lr){4-5}
\cmidrule(lr){6-6}
\cmidrule(lr){7-7}
\cmidrule(lr){8-8}
\cmidrule(lr){9-9}
\cmidrule(lr){10-10}
\cmidrule(lr){11-11}
\cmidrule(lr){12-12}

Cut & Method &
ppl$\downarrow$ &
ppl$\downarrow$ & acc$\uparrow$ &
acc$_n$$\uparrow$ &
acc$\uparrow$ &
acc$\uparrow$ &
acc$_n$$\uparrow$ &
acc$\uparrow$ &
acc$\uparrow$ &
acc$\uparrow$ \\

\midrule

\rowcolor{gray!15}
0\% & Full
& 13.64 & 3.63 & 60.2
& 53.3 & 71.9 & 60.4
& 33.4 & 59.0 & 25.2 & 51.91 \\

\midrule








\multirow{5}{*}{\rotatebox[origin=c]{90}{\textbf{50\%}}}

& Random
& 19.92 & 21.97 & 20.6
& 47.9 & 68.3 & 55.3
& 26.4 & 54.6 & 21.4 & 41.90 \\

& LAST
& 16.55 & 10.05 & 36.0
& \textbf{52.3} & \underline{71.2} & \underline{59.5}
& 31.1 & \textbf{59.0}
& 22.8 & 47.41 \\

& AIRE-Prune
& 16.55 & 10.02 & 35.9
& \textbf{52.3} & \underline{71.2} & \underline{59.5}
& 31.1 & \textbf{59.0}
& 22.8 & 47.40 \\

& GHOST
& \underline{14.35} & \underline{6.91} & \underline{41.9}
& 51.3 & \textbf{71.3} & \underline{59.5}
& \textbf{32.4} & 57.3
& \underline{23.4} & \underline{48.16} \\

\rowcolor{blue!8}
& \textbf{SURCO}
& \textbf{13.85} & \textbf{4.31} & \textbf{55.5}
& \underline{52.1} & \underline{71.2} & \textbf{60.2}
& \underline{31.4} & \underline{58.6}
& \textbf{23.8} & \textbf{50.40} \\

\bottomrule
\end{tabular}
\end{table}

\paragraph{Ablation: survivor compensation}
\label{sec:exp_comp_ablation}

The central mechanism can be isolated without changing the pruning mask or
layer budget. For each selector, we take the method exactly as produced by its
own score and allocation rule and then add only our closed-form survivor
compensation. Table~\ref{tab:comp_ablation_full} reports the fully populated
matched-mask experiment at 37.5\% state removal on Mamba-3 SISO-1.5B.
Compensation improves both real-world recall and prose NIAH for every selector,
showing that the effect is complementary to state selection rather than a
consequence of choosing a different mask. This implies SURCO is not limited to its own method but our contribution also enhances the performance of other methods.
\begin{table*}[t]
\centering
\caption{\textbf{Fixed-mask survivor compensation on Mamba-3 SISO-1.5B
at 37.5\% state removal.}
For each method, the pruning mask and layer allocation are held fixed.
The second row adds only SURCO's survivor compensation.
Real-world retrieval uses 2048-token contexts; NIAH is evaluated at
1K, 2K, and 4K. Higher is better.}
\label{tab:comp_ablation_full}

\setlength{\tabcolsep}{3.0pt}
\renewcommand{\arraystretch}{1.05}

\resizebox{\textwidth}{!}{%
\begin{tabular}{@{}l|
rrrrrr|r|
rrr|r|
rrr|r|
rrr|r|@{}}
\toprule

&
\multicolumn{7}{c}{\textbf{Real-world retrieval (2K Context)}}
&
\multicolumn{4}{c}{\textbf{NIAH-Single-1}}
&
\multicolumn{4}{c}{\textbf{NIAH-Single-2}}
&
\multicolumn{4}{c}{\textbf{NIAH-Single-3}}
\\

\cmidrule(lr){2-8}
\cmidrule(lr){9-12}
\cmidrule(lr){13-16}
\cmidrule(lr){17-20}

 Method
& SWDE & SQuAD & FDA & TQA & NQ & DROP & Avg.
& 1K & 2K & 4K & Avg.
& 1K & 2K & 4K & Avg.
& 1K & 2K & 4K & Avg.
\\

\midrule

LAST
& 26.8 & 38.8 & 9.0 & 24.5 & 11.5 & 27.3 & 23.0
& 3.0 & 2.7 & 0.0 & 1.9
& 98.0 & 64.7 & 15.3 & 59.3
& 57.3 & 31.3 & 6.0 & 31.5
\\

 \cellcolor{blue!8}\textbf{+ Comp.}
& \cellcolor{blue!8}32.2
& \cellcolor{blue!8}40.0
& \cellcolor{blue!8}10.5
& \cellcolor{blue!8}27.3
& \cellcolor{blue!8}11.8
& \cellcolor{blue!8}32.2
& \cellcolor{blue!8}\textbf{25.7}
& \cellcolor{blue!8}4.0
& \cellcolor{blue!8}3.1
& \cellcolor{blue!8}0.0
& \cellcolor{blue!8}2.4
& \cellcolor{blue!8}98.7
& \cellcolor{blue!8}72.7
& \cellcolor{blue!8}25.3
& \cellcolor{blue!8}65.6
& \cellcolor{blue!8}68.0
& \cellcolor{blue!8}39.3
& \cellcolor{blue!8}9.3
& \cellcolor{blue!8}38.9
\\

\cmidrule(lr){1-20}

AIRE-Prune
& 24.5 & 37.2 & 9.2 & 24.0 & 11.8 & 27.5 & 22.4
& 3.3 & 0.0 & 0.0 & 1.1
& 97.3 & 60.7 & 14.0 & 57.3
& 57.3 & 30.0 & 6.0 & 31.1
\\

 \cellcolor{blue!8}\textbf{+ Comp.}
& \cellcolor{blue!8}32.8
& \cellcolor{blue!8}39.2
& \cellcolor{blue!8}11.2
& \cellcolor{blue!8}25.2
& \cellcolor{blue!8}12.5
& \cellcolor{blue!8}31.5
& \cellcolor{blue!8}\textbf{25.4}
& \cellcolor{blue!8}1.3
& \cellcolor{blue!8}1.3
& \cellcolor{blue!8}0.0
& \cellcolor{blue!8}0.9
& \cellcolor{blue!8}99.3
& \cellcolor{blue!8}68.0
& \cellcolor{blue!8}18.0
& \cellcolor{blue!8}61.8
& \cellcolor{blue!8}69.3
& \cellcolor{blue!8}38.7
& \cellcolor{blue!8}8.7
& \cellcolor{blue!8}38.9
\\

\cmidrule(lr){1-20}

GHOST
& 20.2 & 27.3 & 5.5 & 24.5 & 11.2 & 25.8 & 19.1
& 0.0 & 0.0 & 0.0 & 0.0
& 66.0 & 19.3 & 2.0 & 29.1
& 12.0 & 1.3 & 0.0 & 4.4
\\

 \cellcolor{blue!8}\textbf{+ Comp.}
& \cellcolor{blue!8}26.8
& \cellcolor{blue!8}35.0
& \cellcolor{blue!8}6.0
& \cellcolor{blue!8}25.8
& \cellcolor{blue!8}12.8
& \cellcolor{blue!8}28.0
& \cellcolor{blue!8}\textbf{22.4}
& \cellcolor{blue!8}0.0
& \cellcolor{blue!8}0.0
& \cellcolor{blue!8}0.0
& \cellcolor{blue!8}0.0
& \cellcolor{blue!8}86.7
& \cellcolor{blue!8}46.7
& \cellcolor{blue!8}6.0
& \cellcolor{blue!8}46.5
& \cellcolor{blue!8}31.3
& \cellcolor{blue!8}10.0
& \cellcolor{blue!8}1.3
& \cellcolor{blue!8}14.2
\\

\cmidrule(lr){1-20}

\textsc{SURCO}
& 30.5 & 36.0 & 11.0 & 24.2 & 10.5 & 28.0 & 23.4
& 41.3 & 5.1 & 0.0 & 15.1
& 97.3 & 60.0 & 16.7 & 58.0
& 74.0 & 42.0 & 12.0 & 42.7
\\

\cellcolor{blue!8}\textbf{+ Comp.}
& \cellcolor{blue!8}37.0
& \cellcolor{blue!8}37.0
& \cellcolor{blue!8}13.0
& \cellcolor{blue!8}27.3
& \cellcolor{blue!8}12.8
& \cellcolor{blue!8}28.2
& \cellcolor{blue!8}\textbf{25.9}
& \cellcolor{blue!8}64.0
& \cellcolor{blue!8}10.7
& \cellcolor{blue!8}0.0
& \cellcolor{blue!8}24.9
& \cellcolor{blue!8}99.3
& \cellcolor{blue!8}66.7
& \cellcolor{blue!8}21.3
& \cellcolor{blue!8}62.4
& \cellcolor{blue!8}77.3
& \cellcolor{blue!8}44.0
& \cellcolor{blue!8}12.7
& \cellcolor{blue!8}44.7
\\

\bottomrule
\end{tabular}%
}
\end{table*}

\paragraph{Hardware efficiency}
\label{sec:exp_hardware}

We finally materialize the pruned Mamba-3 SISO/MIMO models so that the recurrent state is
physically smaller rather than masked. Measurements use one NVIDIA H100 80GB,
bfloat16 weights, CUDA graphs, and greedy decoding. State pruning is primarily
a serving-batch optimization: the benefit grows as per-sequence recurrent-state traffic becomes a
larger fraction of memory traffic. At 50\% state removal,at batch
256, for SISO throughput  increases by $1.72\times$ on 443M and $1.86\times$ on 1.5B, while peak
allocated memory falls by 38\% and 36\%, respectively. Similarily, for MIMO throughput increases by $1.67 \times$ for 444M and $1.78 \times$ for 1.5B. 

\section{Conclusion}

We introduced \textsc{SURCO}, a training-free framework for recurrent-state pruning that separates \emph{which states are retained} from \emph{how the retained states are realized to improve performance at fixed state pruning ratio}. By combining response-space state selection, layer-wise budget allocation, and closed-form survivor compensation, \textsc{SURCO} improves quality at a fixed pruning budget without adding decode-time operations. Experiments across Mamba-3 SISO/MIMO and Mamba-2 show that SURCO consistently outperforms prior works at fixed pruning masks, while physically reducing the recurrent state preserves the expected memory and throughput benefits of state pruning.

\newpage

\bibliography{iclr2027_references}

@inproceedings{gu2024mamba,
  title     = {Mamba: Linear-Time Sequence Modeling with Selective State Spaces},
  author    = {Gu, Albert and Dao, Tri},
  booktitle = {First Conference on Language Modeling},
  year      = {2024},
  url       = {https://openreview.net/forum?id=tEYskw1VY2}
}

@inproceedings{dao2024mamba2,
  title     = {Transformers are {SSM}s: Generalized Models and Efficient Algorithms Through Structured State Space Duality},
  author    = {Dao, Tri and Gu, Albert},
  booktitle = {Proceedings of the 41st International Conference on Machine Learning},
  pages     = {10041--10071},
  year      = {2024},
  volume    = {235},
  series    = {Proceedings of Machine Learning Research},
  publisher = {PMLR},
  url       = {https://proceedings.mlr.press/v235/dao24a.html}
}

@inproceedings{lahoti2026mamba3,
  title     = {Mamba-3: Improved Sequence Modeling Using State Space Principles},
  author    = {Lahoti, Aakash and Li, Kevin and Chen, Berlin and Wang, Caitlin and Bick, Aviv and Kolter, J. Zico and Dao, Tri and Gu, Albert},
  booktitle = {International Conference on Learning Representations},
  year      = {2026},
  url       = {https://proceedings.iclr.cc/paper_files/paper/2026/hash/8abd2043b71a074278d5f687947bff9c-Abstract-Conference.html}
}

@article{chen2024stuffedmamba,
  title   = {Stuffed Mamba: State Collapse and State Capacity of {RNN}-Based Long-Context Modeling},
  author  = {Chen, Yingfa and Zhang, Xinrong and Hu, Shengding and Han, Xu and Liu, Zhiyuan and Sun, Maosong},
  journal = {arXiv preprint arXiv:2410.07145},
  year    = {2024},
  url     = {https://arxiv.org/abs/2410.07145}
}

@inproceedings{tianqi2025qmamba,
  title     = {{Q}-Mamba: Towards more efficient Mamba models via post-training quantization},
  author    = {Tianqi, Chen and Chen, Yuanteng and Wang, Peisong and Xu, Weixiang and Zhu, Zeyu and Cheng, Jian},
  booktitle = {Findings of the Association for Computational Linguistics: ACL 2025},
  pages     = {10594--10610},
  year      = {2025},
  publisher = {Association for Computational Linguistics},
  doi       = {10.18653/v1/2025.findings-acl.551},
  url       = {https://aclanthology.org/2025.findings-acl.551/}
}

@inproceedings{munoz2025mambashedder,
  title     = {Mamba-Shedder: Post-Transformer Compression for Efficient Selective Structured State Space Models},
  author    = {Mu{\~n}oz, Juan Pablo and Yuan, Jinjie and Jain, Nilesh},
  booktitle = {Proceedings of the 2025 Conference of the Nations of the Americas Chapter of the Association for Computational Linguistics: Human Language Technologies (Volume 1: Long Papers)},
  pages     = {3851--3863},
  year      = {2025},
  publisher = {Association for Computational Linguistics},
  doi       = {10.18653/v1/2025.naacl-long.195},
  url       = {https://aclanthology.org/2025.naacl-long.195/}
}

@inproceedings{ghattas2025pruning,
  title     = {On Pruning State-Space {LLM}s},
  author    = {Ghattas, Tamer and Hassid, Michael and Schwartz, Roy},
  booktitle = {Proceedings of the 2025 Conference on Empirical Methods in Natural Language Processing},
  pages     = {18800--18814},
  year      = {2025},
  publisher = {Association for Computational Linguistics},
  doi       = {10.18653/v1/2025.emnlp-main.950},
  url       = {https://aclanthology.org/2025.emnlp-main.950/}
}

@inproceedings{gwak2024last,
  title     = {Layer-Adaptive State Pruning for Deep State Space Models},
  author    = {Gwak, Minseon and Moon, Seongrok and Ko, Joohwan and Park, PooGyeon},
  booktitle = {Advances in Neural Information Processing Systems},
  volume    = {37},
  year      = {2024},
  doi       = {10.52202/079017-0339},
  url       = {https://proceedings.neurips.cc/paper_files/paper/2024/hash/14730e0dd6ac1c4a5765310909fd51b1-Abstract-Conference.html}
}

@inproceedings{padhy2026aire,
  title     = {{AIRE}-Prune: Asymptotic Impulse-Response Energy for State Pruning in State Space Models},
  author    = {Padhy, Apurba Prasad and Camacho, Fernando and Mukhopadhyay, Saibal},
  booktitle = {International Conference on Learning Representations},
  year      = {2026},
  url       = {https://openreview.net/forum?id=JLUxTl1Um6}
}

@inproceedings{menezes2026ghost,
  title     = {{GHOST}: Unmasking Phantom States in Mamba2 via Grouped Hidden-state Output-aware Selection \& Truncation},
  author    = {Menezes, Michael and Kyrillidis, Anastasios},
  booktitle = {Proceedings of the International Conference on Machine Learning},
  year      = {2026},
  eprint    = {2602.11408},
  archivePrefix = {arXiv},
  url       = {https://arxiv.org/abs/2602.11408}
}

@article{bhattacharya2026exactstate,
  title   = {An Exact Instrument for State Usage in Selective State-Space Models, and the Input-Driven Migration It Reveals},
  author  = {Bhattacharya, Raktim},
  journal = {arXiv preprint arXiv:2607.11796},
  year    = {2026},
  doi     = {10.48550/arXiv.2607.11796},
  url     = {https://arxiv.org/abs/2607.11796}
}
\bibliographystyle{iclr2027_conference}
\subsection*{AI Use Statement}

In this work, we used generative AI tools for editing and polishing the text, as well as for assisting with software implementation. We did not use generative AI tools to develop theoretical models or conceptual frameworks, formulate mathematical claims, provide critical ingredients for mathematical proofs, assist in writing proofs, propose or refine hypotheses, design or provide feedback on research methodology or experiments, support qualitative or thematic data analysis, or interpret experimental results.

The use of generative AI for generating synthetic datasets, translation, or dataset cleaning and reformatting was not applicable to this work. We additionally used generative AI tools to create or edit software code, summarize or analyze existing literature, and improve the readability and presentation of the manuscript.

All AI-assisted work was reviewed by the authors. LLM-generated code was independently verified and tested for correctness, and all AI-assisted manuscript refinements were checked for technical correctness and accuracy. The authors take full responsibility for the final content of this work, including all text, claims, code, and other artifacts produced with the assistance of generative AI.
\appendix
\section{Appendix}
\subsection{Derivations for SURCO}
\label{app:surco_derivations}

This appendix expands the algebra used in Section~\ref{sec:method}. We state the
derivations for one layer and suppress the layer index $\ell$ for readability.
All results use the post-output-projection calibration responses from
Section~\ref{sec:method_response}, so the reconstruction norm is Euclidean.

\subsection{Calibration least squares and the Gram matrix}

At calibration position $(s,t)$ let $\mathbf M_t^{(s)}\in\mathbb R^{D\times m}$
contain the per-unit responses and let $\mathbf y_t^{(s)}=\mathbf M_t^{(s)}\mathbf1$.
For survivor set $\mathcal R$, the reconstruction objective is
\begin{align}
\mathcal L(\mathcal R,\mathbf g)
&=\frac12\sum_{s,t}\left\|
\mathbf M_t^{(s)}\mathbf1-\mathbf M_{t,\mathcal R}^{(s)}\mathbf g
\right\|_2^2. \label{eq:app_loss}
\end{align}
Expanding the quadratic and defining
\(
\mathbf G=\sum_{s,t}(\mathbf M_t^{(s)})^\top\mathbf M_t^{(s)}
\)
gives
\begin{align}
\mathcal L(\mathcal R,\mathbf g)
=\mathrm{const}
-\mathbf g^\top(\mathbf G\mathbf1)_{\mathcal R}
+\frac12\mathbf g^\top\mathbf G_{\mathcal R\mathcal R}\mathbf g.
\label{eq:app_quadratic}
\end{align}
Thus, for the response-reconstruction problem, the accumulated calibration
responses enter the algebra only through the small Gram matrix.

\subsection{Conditional necessity}

To measure the necessity of unit $u$, write the Gram matrix after permuting
$u$ to the first position as
\[
\mathbf G=
\begin{bmatrix}
G_{uu} & \mathbf G_{u,-u}\\
\mathbf G_{-u,u} & \mathbf G_{-u,-u}
\end{bmatrix}.
\]
Approximating the response of unit $u$ by a linear combination
$\mathbf a$ of the remaining responses gives residual energy
\begin{align}
\frac12\sum_{s,t}\left\|
\mathbf m_{t,u}^{(s)}-\mathbf M_{t,-u}^{(s)}\mathbf a
\right\|_2^2
=\frac12\left(
G_{uu}-2\mathbf a^\top\mathbf G_{-u,u}
+\mathbf a^\top\mathbf G_{-u,-u}\mathbf a\right).
\end{align}
The minimizer is
$\mathbf a^\star=\mathbf G_{-u,-u}^{-1}\mathbf G_{-u,u}$, yielding
\begin{align}
\nu_u
=G_{uu}-\mathbf G_{u,-u}\mathbf G_{-u,-u}^{-1}\mathbf G_{-u,u}.
\end{align}
By the block-inverse identity, the Schur complement satisfies
\(
(\mathbf G^{-1})_{uu}=1/\nu_u
\), hence
\(
\nu_u=1/(\mathbf G^{-1})_{uu}
\)
when $\mathbf G$ is nonsingular.

\subsection{Normalization of mixed pruning-unit sizes}

The conditional necessity $\nu_u$ is computed for an admissible pruning unit.
For a non-rotary unit this is one real state coordinate, whereas for a rotary
unit the response is the joint contribution of the two real coordinates of one
complex mode. Let $c_u=|u|\in\{1,2\}$ denote this physical-coordinate cost.
SURCO therefore uses
\begin{align}
s_u=\frac{\nu_u}{c_u}
\end{align}
for within-layer ranking. In particular, a rotary pair uses $s_u=\nu_u/2$.
This does not treat its two coordinates as independent candidates: the pair is
represented by one column in the unit-response geometry, receives one score,
and is always retained or removed jointly. Dividing by $c_u$ expresses the
estimated irreducible response energy per physical state coordinate, making the
ranking comparable between one-coordinate and two-coordinate units.

For a requested physical-coordinate budget $b$, units are ordered by increasing
$s_u$ and the lowest-scoring units are selected until the corresponding
attainable cumulative cost equals $b$. This produces the complete removal set
$\mathcal P(b)$ and survivor set $\mathcal R(b)=\mathcal U\setminus\mathcal P(b)$.
No compensation solve is performed between individual selections.

\subsection{Closed-form survivor compensation}

Differentiating \eqref{eq:app_quadratic} with respect to $\mathbf g$ gives
\[
\nabla_{\mathbf g}\mathcal L
=\mathbf G_{\mathcal R\mathcal R}\mathbf g
-(\mathbf G\mathbf1)_{\mathcal R}.
\]
Setting the gradient to zero yields
\begin{align}
\mathbf g_{\mathcal R}^\star
=\mathbf G_{\mathcal R\mathcal R}^{-1}(\mathbf G\mathbf1)_{\mathcal R}.
\end{align}
Since plain pruning corresponds to the feasible point $\mathbf g=\mathbf1$,
optimal compensation satisfies
\[
\mathcal L(\mathcal R,\mathbf g_{\mathcal R}^\star)
\leq \mathcal L(\mathcal R,\mathbf1).
\]
This guarantee concerns the unregularized calibration reconstruction objective.
The implementation adds a scale-normalized ridge term only to stabilize the
linear solve.

\subsection{Why no additional output metric is needed}

Suppose a pre-projection unit response is $\mathbf r_u$ and the monitored
output is obtained through a linear map $\mathbf P$, so that
$\mathbf m_u=\mathbf P\mathbf r_u$. Computing the Gram matrix at the monitored
point gives
\[
\mathbf m_u^\top\mathbf m_v
=\mathbf r_u^\top\mathbf P^\top\mathbf P\mathbf r_v.
\]
Thus a weighted pre-projection geometry with
$\mathbf Q=\mathbf P^\top\mathbf P$ is exactly equivalent to ordinary
Euclidean geometry after projection. SURCO records the responses after the
output projection directly, so the main text uses
$\mathbf G=\sum\mathbf M^\top\mathbf M$ and does not introduce an additional
$\mathbf Q$.

\subsection{Additional Mamba-3 Results}
\label{app:full_mamba3}
Table \ref{tab:m3_lm_full_appendix} \& \ref{tab:m3_mimo_lm_appendix} have the complete Mamba-3 result across 4 model sizes for the FineWeb-Edu and lm-harness benchmarks
\begin{table}[t]
\centering
\footnotesize
\setlength{\tabcolsep}{4.0pt}
\renewcommand{\arraystretch}{1.03}

\caption{\textbf{Downstream language modeling at 50\% state removal.}
Full Mamba-3 models are shown for reference. Random denotes uniform random
state removal (median over three seeds). Baselines are LAST~\citep{gwak2024last},
AIRE-Prune~\citep{padhy2026aire}, and GHOST~\citep{menezes2026ghost}.
Among pruned models, best results are \textbf{bolded} and second best are
\underline{underlined}.}

\label{tab:m3_lm_full_appendix}

\begin{tabular}{@{}c| l| rrrrrrrrr|r@{}}
\toprule

\multicolumn{2}{c}{\textbf{Mamba-3 SISO}} &
\multicolumn{1}{c}{FW-Edu} &
\multicolumn{2}{c}{LAMBADA} &
\multicolumn{1}{c}{HellaS.} &
\multicolumn{1}{c}{PIQA} &
\multicolumn{1}{c}{ARC-E} &
\multicolumn{1}{c}{ARC-C} &
\multicolumn{1}{c}{WinoGr.} &
\multicolumn{1}{c}{OBQA} &
\multicolumn{1}{c}{Avg.} \\

\cmidrule(lr){1-2}
\cmidrule(lr){3-3}
\cmidrule(lr){4-5}
\cmidrule(lr){6-6}
\cmidrule(lr){7-7}
\cmidrule(lr){8-8}
\cmidrule(lr){9-9}
\cmidrule(lr){10-10}
\cmidrule(lr){11-11}
\cmidrule(lr){12-12}

Size & Method &
ppl$\downarrow$ &
ppl$\downarrow$ & acc$\uparrow$ &
acc$_n$$\uparrow$ &
acc$\uparrow$ &
acc$\uparrow$ &
acc$_n$$\uparrow$ &
acc$\uparrow$ &
acc$\uparrow$ &
acc$\uparrow$ \\

\midrule

\rowcolor{gray!15}\multirow{6}{*}{\rotatebox[origin=c]{90}{\textbf{180M}}}
 & Full
& 17.18 & 17.05 & 33.7 & 44.7 & 67.8 & 62.5 & 31.8 & 52.8 & 21.2 & 44.93 \\
\cmidrule(lr){2-12}

& Random
& 1{,}065.84 & 26{,}685 & 0.0 & 27.7 & 53.8 & 27.2 & 26.4 & 50.7 & 16.4 & 28.95 \\

& LAST
& \underline{22.20} & \underline{25.65} & 29.0
& \textbf{44.0} & 66.5 & 60.4 & 26.8 & 50.9
& \textbf{21.2} & 42.67 \\

& AIRE-Prune
& 22.32 & 34.00 & 26.1
& 43.1 & 66.0 & \underline{60.7} & \underline{29.8}
& 50.1 & 20.6 & 42.34 \\

& GHOST
& 23.40 & 27.89 & \underline{29.6}
& \underline{43.2} & \underline{66.6} & 59.6
& \textbf{30.1} & \underline{51.6} & \textbf{21.2}
& \underline{43.13} \\

\rowcolor{blue!8}& \textbf{SURCO}
& \textbf{18.96} & \textbf{19.62} & \textbf{31.4}
& \underline{43.2} & \textbf{66.9} & \textbf{61.8}
& \textbf{30.1} & \textbf{52.5} & \underline{20.8}
& \textbf{43.80} \\

\midrule

\rowcolor{gray!15}\multirow{6}{*}{\rotatebox[origin=c]{90}{\textbf{440M}}}
& Full
& 13.57 & 9.56 & 43.3 & 49.9 & 70.3 & 68.9 & 35.8 & 55.7 & 26.2 & 50.02 \\
\cmidrule(lr){2-12}

& Random
& 87.17 & 259.62 & 6.2 & 37.5 & 61.6 & 49.5 & 26.8 & 51.5 & 17.6 & 35.90 \\

& LAST
& 15.89 & \underline{14.55} & \underline{35.4}
& 48.3 & \textbf{69.8} & \textbf{68.1}
& 33.8 & 54.5 & \underline{26.0} & \underline{47.99} \\

& AIRE-Prune
& \underline{15.31} & 15.16 & 33.8
& \underline{49.3} & \underline{69.5} & 66.0
& 32.8 & 54.7 & \textbf{27.2} & 47.62 \\

& GHOST
& 18.45 & 49.17 & 17.6
& 47.7 & 69.1 & \underline{67.0}
& \textbf{34.8} & \underline{55.0} & 24.2 & 45.05 \\

\rowcolor{blue!8}& \textbf{SURCO}
& \textbf{14.32} & \textbf{11.15} & \textbf{40.3}
& \textbf{49.6} & 69.2 & \underline{67.0}
& \underline{34.1} & \textbf{56.2} & \textbf{27.2}
& \textbf{49.09} \\

\midrule

\rowcolor{gray!15}\multirow{6}{*}{\rotatebox[origin=c]{90}{\textbf{880M}}}
& Full
& 11.89 & 7.57 & 46.5 & 54.8 & 73.9 & 74.7 & 39.5 & 57.1 & 29.6 & 53.73 \\
\cmidrule(lr){2-12}

& Random
& 25.64 & 53.07 & 15.8 & 44.0 & 67.2 & 61.4 & 29.4 & 52.3 & 19.0 & 41.50 \\

& LAST
& 13.23 & \textbf{9.40} & \textbf{43.2}
& \underline{52.3} & \underline{72.6} & 72.3
& \underline{37.1} & \textbf{56.3} & 29.0
& \underline{51.81} \\

& AIRE-Prune
& \underline{13.18} & 11.77 & 37.7
& 52.1 & 72.3 & \textbf{72.8}
& \underline{37.1} & \underline{55.8}
& \underline{29.2} & 51.01 \\

& GHOST
& 14.16 & 23.48 & 24.9
& 51.8 & \textbf{72.7} & \underline{72.6}
& \textbf{38.1} & 54.9 & 28.4 & 49.06 \\

\rowcolor{blue!8}& \textbf{SURCO}
& \textbf{12.65} & \underline{9.59} & \underline{41.2}
& \textbf{53.6} & 72.4 & \underline{72.6}
& 36.8 & 55.3 & \textbf{30.6}
& \textbf{51.97} \\

\midrule

\rowcolor{gray!15}\multirow{6}{*}{\rotatebox[origin=c]{90}{\textbf{1.5B}}}
& Full
& 11.09 & 6.96 & 48.0 & 55.7 & 73.9 & 76.5 & 42.8 & 61.0 & 29.0 & 55.28 \\
\cmidrule(lr){2-12}

& Random
& 19.17 & 36.06 & 18.5 & 48.9 & 70.8 & 69.3 & 32.1 & 52.5 & 22.0 & 44.71 \\

& LAST
& \underline{12.26} & 10.87 & \underline{38.1}
& 53.5 & 73.6 & 73.7 & 38.8
& \underline{57.5} & \underline{28.2} & 51.91 \\

& AIRE-Prune
& 12.38 & \underline{10.83} & \underline{38.1}
& \underline{54.1} & \textbf{74.1} & \underline{74.2}
& \underline{39.8} & 56.7 & 27.8
& \underline{52.12} \\

& GHOST
& 13.05 & 23.72 & 24.1
& 53.1 & \underline{73.8} & \textbf{76.1}
& \textbf{42.1} & 56.0 & \underline{28.2} & 50.50 \\

\rowcolor{blue!8}& \textbf{SURCO}
& \textbf{11.73} & \textbf{9.37} & \textbf{42.5}
& \textbf{55.0} & 73.3 & 73.3
& \textbf{42.1} & \textbf{59.4} & \textbf{29.8}
& \textbf{53.65} \\

\bottomrule
\end{tabular}
\end{table}

\begin{table}[t]
\centering
\footnotesize
\setlength{\tabcolsep}{4.0pt}
\renewcommand{\arraystretch}{1.03}

\caption{\textbf{Downstream language modeling for Mamba-3 MIMO at 50\% state removal.}
Full models are shown for reference. Random denotes uniform random state removal
(median over three seeds). Baselines are LAST~\citep{gwak2024last},
AIRE-Prune~\citep{padhy2026aire}, and GHOST~\citep{menezes2026ghost}.
Among pruned models, best results are \textbf{bolded} and second best are
\underline{underlined}.}

\label{tab:m3_mimo_lm_appendix}

\begin{tabular}{@{}c| l| rrrrrrrrr|r@{}}
\toprule

\multicolumn{2}{c}{\textbf{Mamba-3 MIMO}} &
\multicolumn{1}{c}{FW-Edu} &
\multicolumn{2}{c}{LAMBADA} &
\multicolumn{1}{c}{HellaS.} &
\multicolumn{1}{c}{PIQA} &
\multicolumn{1}{c}{ARC-E} &
\multicolumn{1}{c}{ARC-C} &
\multicolumn{1}{c}{WinoGr.} &
\multicolumn{1}{c}{OBQA} &
\multicolumn{1}{c}{Avg.} \\

\cmidrule(lr){1-2}
\cmidrule(lr){3-3}
\cmidrule(lr){4-5}
\cmidrule(lr){6-6}
\cmidrule(lr){7-7}
\cmidrule(lr){8-8}
\cmidrule(lr){9-9}
\cmidrule(lr){10-10}
\cmidrule(lr){11-11}
\cmidrule(lr){12-12}

Size & Method &
ppl$\downarrow$ &
ppl$\downarrow$ & acc$\uparrow$ &
acc$_n$$\uparrow$ &
acc$\uparrow$ &
acc$\uparrow$ &
acc$_n$$\uparrow$ &
acc$\uparrow$ &
acc$\uparrow$ &
acc$\uparrow$ \\

\midrule

\multirow{6}{*}{\rotatebox[origin=c]{90}{\textbf{180M}}}

& \cellcolor{gray!15} Full
& \cellcolor{gray!15} 16.97
& \cellcolor{gray!15} 16.17
& \cellcolor{gray!15} 34.1
& \cellcolor{gray!15} 45.7
& \cellcolor{gray!15} 68.2
& \cellcolor{gray!15} 62.3
& \cellcolor{gray!15} 29.4
& \cellcolor{gray!15} 49.4
& \cellcolor{gray!15} 22.2
& \cellcolor{gray!15} 44.47 \\

\cmidrule(lr){2-12}

& Random
& 55.55 & 454.19 & 5.1
& 35.3 & 60.2 & 47.4 & 23.4
& 49.9 & 14.8 & 33.72 \\

& LAST
& 35.81 & 145.99 & 10.3
& 41.7 & 63.9 & 55.8
& \underline{27.4} & 48.3
& \underline{17.6} & 37.85 \\

& AIRE-Prune
& 33.01 & 148.19 & 10.1
& 42.6 & 64.7 & 56.8
& 26.1 & \underline{50.7}
& \underline{17.6} & 38.37 \\

& GHOST
& \underline{30.67} & \underline{48.67} & \underline{20.3}
& \underline{43.3} & \underline{64.9} & \underline{57.4}
& \textbf{28.8} & \underline{50.7}
& 17.2 & \underline{40.36} \\

& \cellcolor{blue!8}\textbf{SURCO}
& \cellcolor{blue!8}\textbf{20.32}
& \cellcolor{blue!8}\textbf{21.79}
& \cellcolor{blue!8}\textbf{30.8}
& \cellcolor{blue!8}\textbf{44.3}
& \cellcolor{blue!8}\textbf{67.0}
& \cellcolor{blue!8}\textbf{60.2}
& \cellcolor{blue!8}27.1
& \cellcolor{blue!8}\textbf{50.9}
& \cellcolor{blue!8}\textbf{19.8}
& \cellcolor{blue!8}\textbf{42.87} \\

\midrule

\multirow{6}{*}{\rotatebox[origin=c]{90}{\textbf{440M}}}

& \cellcolor{gray!15} Full
& \cellcolor{gray!15} 13.64
& \cellcolor{gray!15} 9.04
& \cellcolor{gray!15} 44.7
& \cellcolor{gray!15} 50.5
& \cellcolor{gray!15} 70.6
& \cellcolor{gray!15} 70.2
& \cellcolor{gray!15} 40.1
& \cellcolor{gray!15} 57.1
& \cellcolor{gray!15} 24.6
& \cellcolor{gray!15} 51.11 \\

\cmidrule(lr){2-12}

& Random
& 30.25 & 74.95 & 16.4
& 43.5 & 65.1 & 57.2
& 28.4 & 51.2 & 17.4 & 40.41 \\

& LAST
& 32.80 & 51.86 & 21.0
& 44.3 & 65.8 & 58.6
& 29.4 & 51.4
& \underline{21.4} & 41.70 \\

& AIRE-Prune
& 34.70 & 64.69 & 18.3
& 44.7 & 66.2 & 58.1
& \underline{30.4} & 52.6
& \underline{21.4} & 41.68 \\

& GHOST
& \underline{25.34} & \underline{40.90} & \underline{22.6}
& \underline{45.7} & \underline{67.4} & \underline{61.4}
& 28.8 & \underline{53.4}
& 21.0 & \underline{42.90} \\

& \cellcolor{blue!8}\textbf{SURCO}
& \cellcolor{blue!8}\textbf{15.02}
& \cellcolor{blue!8}\textbf{10.79}
& \cellcolor{blue!8}\textbf{42.0}
& \cellcolor{blue!8}\textbf{50.7}
& \cellcolor{blue!8}\textbf{69.1}
& \cellcolor{blue!8}\textbf{67.9}
& \cellcolor{blue!8}\textbf{34.8}
& \cellcolor{blue!8}\textbf{53.9}
& \cellcolor{blue!8}\textbf{25.0}
& \cellcolor{blue!8}\textbf{49.05} \\

\midrule

\multirow{6}{*}{\rotatebox[origin=c]{90}{\textbf{880M}}}

& \cellcolor{gray!15} Full
& \cellcolor{gray!15} 11.70
& \cellcolor{gray!15} 7.46
& \cellcolor{gray!15} 47.8
& \cellcolor{gray!15} 55.9
& \cellcolor{gray!15} 73.8
& \cellcolor{gray!15} 74.4
& \cellcolor{gray!15} 43.5
& \cellcolor{gray!15} 59.2
& \cellcolor{gray!15} 29.0
& \cellcolor{gray!15} 54.81 \\

\cmidrule(lr){2-12}

& Random
& 24.96 & 41.35 & \underline{20.2}
& 46.9 & 68.4 & 60.4
& 28.8 & 53.0 & 19.2 & 42.97 \\

& LAST
& 22.22 & 55.80 & 18.0
& 50.1 & 70.5 & 64.0
& 30.1 & 54.8 & 23.6 & 44.43 \\

& AIRE-Prune
& 23.84 & 68.61 & 15.8
& 48.7 & 70.3 & 62.8
& 31.4 & \underline{55.1}
& 23.4 & 43.94 \\

& GHOST
& \underline{18.71} & \underline{41.15} & \underline{20.2}
& \underline{50.9} & \underline{70.7} & \underline{66.0}
& \underline{32.1} & 53.1
& \underline{24.0} & \underline{45.28} \\

& \cellcolor{blue!8}\textbf{SURCO}
& \cellcolor{blue!8}\textbf{12.81}
& \cellcolor{blue!8}\textbf{9.63}
& \cellcolor{blue!8}\textbf{42.6}
& \cellcolor{blue!8}\textbf{54.3}
& \cellcolor{blue!8}\textbf{73.4}
& \cellcolor{blue!8}\textbf{73.0}
& \cellcolor{blue!8}\textbf{40.8}
& \cellcolor{blue!8}\textbf{57.5}
& \cellcolor{blue!8}\textbf{27.6}
& \cellcolor{blue!8}\textbf{52.75} \\

\midrule

\multirow{6}{*}{\rotatebox[origin=c]{90}{\textbf{1.5B}}}

& \cellcolor{gray!15} Full
& \cellcolor{gray!15} 10.83
& \cellcolor{gray!15} 6.79
& \cellcolor{gray!15} 50.4
& \cellcolor{gray!15} 57.1
& \cellcolor{gray!15} 74.0
& \cellcolor{gray!15} 75.8
& \cellcolor{gray!15} 40.5
& \cellcolor{gray!15} 60.9
& \cellcolor{gray!15} 30.6
& \cellcolor{gray!15} 55.61 \\

\cmidrule(lr){2-12}

& Random
& 18.68 & 41.32 & 20.4
& 48.7 & 69.7 & 66.7
& 31.4 & 53.6 & 22.6 & 45.41 \\

& LAST
& 15.71 & 32.48 & 24.3
& 52.4 & 71.3 & 73.9
& 37.1 & 56.8
& \underline{29.0} & 49.26 \\

& AIRE-Prune
& 15.67 & 34.17 & 23.5
& \underline{52.5} & 71.2 & 73.3
& 35.8 & \underline{57.1}
& \underline{29.0} & 48.93 \\

& GHOST
& \underline{13.99} & \underline{29.40} & \underline{25.3}
& 52.3 & \underline{72.0} & \underline{74.2}
& \underline{37.5} & 56.0
& \underline{29.6} & \underline{49.56} \\

& \cellcolor{blue!8}\textbf{SURCO}
& \cellcolor{blue!8}\textbf{11.47}
& \cellcolor{blue!8}\textbf{8.26}
& \cellcolor{blue!8}\textbf{45.8}
& \cellcolor{blue!8}\textbf{56.2}
& \cellcolor{blue!8}\textbf{73.7}
& \cellcolor{blue!8}\textbf{76.0}
& \cellcolor{blue!8}\textbf{42.5}
& \cellcolor{blue!8}\textbf{59.9}
& \cellcolor{blue!8}\textbf{31.6}
& \cellcolor{blue!8}\textbf{55.08} \\

\bottomrule
\end{tabular}
\end{table}
\subsection{Additional Mamba-2 Results}
\label{app:full_mamba2}
\begin{table}[t]
\centering
\footnotesize
\setlength{\tabcolsep}{4.0pt}
\renewcommand{\arraystretch}{1.04}

\caption{\textbf{Generalization to Mamba-2-780M.}
Among pruned models within each pruning
budget, best results are \textbf{bolded} and second best are
\underline{underlined}.}
\label{tab:m2_full_appendix}

\begin{tabular}{@{}c l rrrrrrrrrr@{}}
\toprule

\multicolumn{2}{c}{\textbf{Mamba-2-780M}} &
\multicolumn{1}{c}{FW-Edu} &
\multicolumn{2}{c}{LAMBADA} &
\multicolumn{1}{c}{HellaS.} &
\multicolumn{1}{c}{PIQA} &
\multicolumn{1}{c}{ARC-E} &
\multicolumn{1}{c}{ARC-C} &
\multicolumn{1}{c}{WinoGr.} &
\multicolumn{1}{c}{OBQA} &
\multicolumn{1}{c}{Avg.} \\

\cmidrule(lr){1-2}
\cmidrule(lr){3-3}
\cmidrule(lr){4-5}
\cmidrule(lr){6-6}
\cmidrule(lr){7-7}
\cmidrule(lr){8-8}
\cmidrule(lr){9-9}
\cmidrule(lr){10-10}
\cmidrule(lr){11-11}
\cmidrule(lr){12-12}

Cut & Method &
ppl$\downarrow$ &
ppl$\downarrow$ & acc$\uparrow$ &
acc$_n$$\uparrow$ &
acc$\uparrow$ &
acc$\uparrow$ &
acc$_n$$\uparrow$ &
acc$\uparrow$ &
acc$\uparrow$ &
acc$\uparrow$ \\

\midrule

\rowcolor{gray!15}
0\% & Full
& 13.64 & 3.63 & 60.2
& 53.3 & 71.9 & 60.4
& 33.4 & 59.0 & 25.2 & 51.91 \\

\midrule

\multirow{5}{*}{\rotatebox[origin=c]{90}{\textbf{25\%}}}

& Random
& 20.88 & 6.37 & 44.9
& 50.7 & \underline{71.8} & 57.0
& 31.8 & 57.0 & 22.8 & 48.21 \\

& LAST
& 208.99 & 15.03 & 43.9
& 51.9 & 70.5 & \textbf{60.9}
& 31.4 & 58.5 & \underline{24.2} & 48.76 \\

& AIRE-Prune
& 208.99 & 15.03 & 43.9
& 51.9 & 70.5 & \underline{60.7}
& 31.4 & 58.5 & \underline{24.2} & 48.74 \\

& GHOST
& \underline{13.78} & \underline{4.61} & \underline{52.6}
& \underline{52.6} & 71.2 & 60.2
& \textbf{34.4} & \textbf{59.4}
& 23.6 & \underline{50.57} \\

\rowcolor{blue!8}
& \textbf{SURCO}
& \textbf{13.66} & \textbf{3.67} & \textbf{59.6}
& \textbf{53.1} & \textbf{71.9} & 60.2
& \underline{32.8} & \underline{59.2}
& \textbf{25.0} & \textbf{51.68} \\

\midrule

\multirow{5}{*}{\rotatebox[origin=c]{90}{\textbf{50\%}}}

& Random
& 19.92 & 21.97 & 20.6
& 47.9 & 68.3 & 55.3
& 26.4 & 54.6 & 21.4 & 41.90 \\

& LAST
& 16.55 & 10.05 & 36.0
& \textbf{52.3} & \underline{71.2} & \underline{59.5}
& 31.1 & \textbf{59.0}
& 22.8 & 47.41 \\

& AIRE-Prune
& 16.55 & 10.02 & 35.9
& \textbf{52.3} & \underline{71.2} & \underline{59.5}
& 31.1 & \textbf{59.0}
& 22.8 & 47.40 \\

& GHOST
& \underline{14.35} & \underline{6.91} & \underline{41.9}
& 51.3 & \textbf{71.3} & \underline{59.5}
& \textbf{32.4} & 57.3
& \underline{23.4} & \underline{48.16} \\

\rowcolor{blue!8}
& \textbf{SURCO}
& \textbf{13.85} & \textbf{4.31} & \textbf{55.5}
& \underline{52.1} & \underline{71.2} & \textbf{60.2}
& \underline{31.4} & \underline{58.6}
& \textbf{23.8} & \textbf{50.40} \\

\bottomrule
\end{tabular}
\end{table}

\subsection{Layer-wise Pruning Allocation}
\label{sec:allocation_shape}

\begin{figure*}[t]
    \centering
    \includegraphics[width=\textwidth]{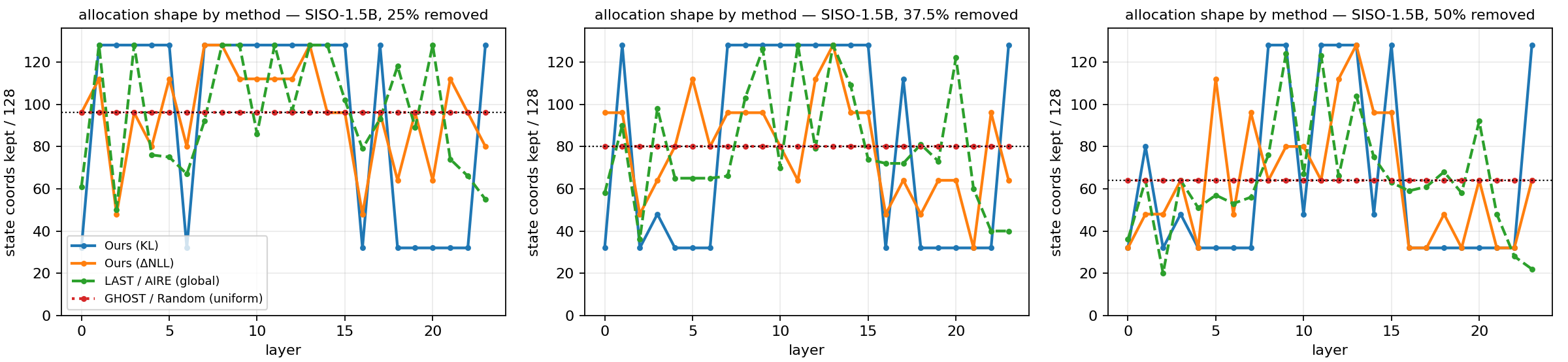}
    \caption{
    \textbf{Layer-wise state allocation for SISO-1.5B.}
    Number of retained state coordinates per layer at 25\%, 37.5\%, and
    50\% pruning. The dotted line denotes uniform allocation under the same
    global budget. SURCO exhibits a structured depth-wise progression:
    pruning is concentrated first in later layers, then extends toward earlier
    layers, while the middle layers remain comparatively protected as the
    pruning budget increases.
    }
    \label{fig:allocation_shape}
\end{figure*}

Figure~\ref{fig:allocation_shape} shows how the retained state budget is
distributed across layers of SISO-1.5B as pruning increases. A notable pattern
emerges for SURCO: pruning is initially concentrated in the later layers,
then progressively extends toward the earlier layers, while the middle layers
remain comparatively protected until the most aggressive pruning regime.
This structured progression differs from the approximately uniform allocation
of random pruning and indicates a clear depth-dependent variation in state
redundancy.

\begingroup
\color{blue}
\subsection{Additional Results}
\label{app:additional_results}

We present additional experiments to evaluate the robustness,
computational overhead, component-wise contributions, long-context
behavior, and compatibility of SURCO with coarse-grained pruning.
These experiments complement the main results by examining
calibration sensitivity, isolating the individual components of
SURCO on Mamba-3 MIMO, evaluating longer context lengths, and
comparing against Mamba-Shedder.

\subsubsection{Calibration Size and Distribution Robustness}
\label{app:calibration_robustness}

\paragraph{Experimental setup.}
We evaluate the sensitivity of SURCO to the calibration size and
data distribution on Mamba-3 SISO-443M at 50\% recurrent-state
removal. We conduct two controlled experiments.

First, we vary the FineWeb-Edu calibration set from 4 to 64
sequences, corresponding to 8,192--131,072 tokens, while keeping
the pruning procedure and downstream evaluation unchanged.
Second, we fix the calibration budget at 16,384 tokens and
compare four calibration sources: FineWeb-Edu, WikiText, Math,
and Code. All experiments use the same pruning and downstream
evaluation procedure.

\begin{table}[t]
\centering
\caption{Sensitivity to calibration size on Mamba-3
SISO-443M at 50\% recurrent-state removal.
Lower FineWeb-Edu perplexity and higher LM average
are better.}
\label{tab:calibration_size}
\small
\begin{tabular}{rrrr}
\hline
Sequences & Tokens & FW-Edu PPL $\downarrow$
& LM Avg. $\uparrow$ \\
\hline
4  & 8,192   & 14.436 & 49.17 \\
\textbf{8 (default)} & \textbf{16,384}
   & \textbf{14.333} & \textbf{49.30} \\
16 & 32,768  & 14.383 & 49.12 \\
32 & 65,536  & 14.361 & 49.08 \\
64 & 131,072 & 14.361 & 49.07 \\
\hline
\end{tabular}
\end{table}

\begin{table}[t]
\centering
\caption{Sensitivity to calibration data source on
Mamba-3 SISO-443M at 50\% state removal.
The calibration budget is fixed at 16,384 tokens.}
\label{tab:calibration_source}
\small
\begin{tabular}{lrr}
\hline
Calibration source & FW-Edu PPL $\downarrow$
& LM Avg. $\uparrow$ \\
\hline
\textbf{FineWeb-Edu} & \textbf{14.333} & \textbf{49.30} \\
WikiText & 14.586 & 48.86 \\
Math & 14.565 & 48.70 \\
Code & 14.553 & 48.35 \\
\hline
\end{tabular}
\end{table}

\paragraph{Results.}
Table~\ref{tab:calibration_size} shows that SURCO is relatively
insensitive to calibration size. Across 4--64 sequences,
LM average varies by only 0.23 points, while FineWeb-Edu
perplexity varies by approximately 0.10. Increasing the
calibration budget beyond the default eight sequences does
not provide a consistent improvement.

Table~\ref{tab:calibration_source} further demonstrates
robustness to calibration distribution. Across four different
sources, LM average varies by 0.95 points and FineWeb-Edu
perplexity by 0.253. Even with out-of-distribution calibration
data, performance remains competitive with the default
FineWeb-Edu calibration.

These results indicate that SURCO does not require a large
or narrowly matched calibration dataset to obtain useful
state-selection and compensation estimates.

\subsubsection{Offline Computational Overhead}
\label{app:offline_overhead}

\paragraph{Experimental setup.}
We profile SURCO on a single NVIDIA H100 GPU across
Mamba-3 SISO and MIMO checkpoints ranging from 187M to
1.5B parameters. We separately measure the time required
for calibration rollout, Gram-matrix inversion, compensation
solves, and physical materialization.

Calibration statistics and KL curves are computed offline
once per checkpoint and reused across pruning budgets.
Reported measurements are obtained from a warm Triton
kernel cache.

\begin{table}[t]
\centering
\caption{Measured offline computational costs of SURCO.
Gram inversion and compensation solves are reported per
layer. Physical materialization is measured per model.}
\label{tab:offline_cost}
\small
\begin{tabular}{lr}
\hline
Operation & Measured cost \\
\hline
Gram inversion & 0.287--0.292 ms/layer \\
Whole-model Gram inversion & 3.5--7.0 ms \\
Compensation solve & 5.5--12.6 ms/model \\
Physical materialization & 0.008--0.017\% \\
\hline
\end{tabular}
\end{table}

\begin{table}[t]
\centering
\caption{End-to-end offline runtime for SURCO across
Mamba-3 model architectures and sizes. KL curves are
computed offline and reused across pruning budgets.}
\label{tab:offline_runtime}
\small
\begin{tabular}{lrr}
\hline
Model & Calibration & KL curves \\
\hline
SISO-187M & 10.0 s & 21.4 s \\
SISO-443M & 18.0 s & 50.9 s \\
SISO-893M & 22.9 s & 51.8 s \\
SISO-1.5B & 23.1 s & 53.8 s \\
MIMO-187M & 39.5 s & 37.4 s \\
MIMO-444M & 44.2 s & 66.5 s \\
MIMO-894M & 50.8 s & 68.2 s \\
MIMO-1.5B & 52.5 s & 70.6 s \\
\hline
\end{tabular}
\end{table}

\paragraph{Results.}
Table~\ref{tab:offline_cost} shows that the additional
matrix operations introduced by SURCO are inexpensive.
The Gram-matrix inversion requires approximately
0.29 ms per layer, while the compensation solves require
only 5.5--12.6 ms per model.

As shown in Table~\ref{tab:offline_runtime}, the main
offline costs arise from calibration rollouts and KL-based
allocation measurements rather than the closed-form
compensation itself.

The additional matrix operations account for only
0.008--0.017\% of the measured pipeline runtime.
Compared with LAST and AIRE-Prune, which require
approximately 21--70 s of offline runtime, SURCO adds
a relatively small amount of computation.

Importantly, these operations are performed offline.
The resulting compensation gains are folded into the
existing readout parameters, so no additional
decode-time operation is introduced.

\subsubsection{Component-wise Ablation on Mamba-3 MIMO}
\label{app:mimo_ablation}

\paragraph{Experimental setup.}
To isolate the contributions of SURCO's three components,
we evaluate Mamba-3 MIMO-1.5B at 50\% recurrent-state
removal. All experiments use the same total state budget.

We examine three controlled comparisons:
(i) survivor compensation with fixed pruning masks and
layer allocations;
(ii) different state selectors with uniform allocation
and compensation enabled; and
(iii) KL-guided allocation against uniform allocation,
holding the SURCO selector and compensation fixed.

\paragraph{Survivor compensation.}
For each pruning method, we retain its original state
selection and layer allocation, and compare the resulting
model before and after applying SURCO's closed-form
survivor compensation.

\begin{table}[t]
\centering
\caption{Effect of survivor compensation on Mamba-3
MIMO-1.5B at 50\% state removal. Masks and allocations
are fixed for each method.}
\label{tab:mimo_compensation}
\small
\begin{tabular}{lrrr}
\hline
Method & No Comp. & + Comp. & Gain \\
\hline
SURCO & 51.99 & \textbf{55.01} & +3.02 \\
LAST & 49.33 & 51.78 & +2.45 \\
AIRE-Prune & 48.97 & 52.04 & +3.07 \\
GHOST & 49.58 & 52.59 & +3.01 \\
\hline
\end{tabular}
\end{table}

\paragraph{Results.}
Table~\ref{tab:mimo_compensation} shows that compensation
consistently improves average language-modeling accuracy
for all four pruning masks. Improvements range from
2.45 to 3.07 points, demonstrating that survivor
compensation is complementary to the underlying
state-selection strategy.

\paragraph{State selection.}
Next, we fix uniform layer allocation and enable
survivor compensation for every selector. This removes
the influence of the layer-allocation strategy and
isolates the effect of selecting different recurrent
states.

\begin{table}[t]
\centering
\caption{State-selection ablation on Mamba-3 MIMO-1.5B
at 50\% state removal. All methods use uniform allocation
and survivor compensation.}
\label{tab:mimo_selection}
\small
\begin{tabular}{lrr}
\hline
Selector & FW-Edu PPL $\downarrow$
& Avg. $\uparrow$ \\
\hline
\textbf{SURCO} & \textbf{11.661} & \textbf{52.93} \\
GHOST & 11.962 & 52.59 \\
LAST & 12.053 & 52.11 \\
AIRE-Prune & 12.213 & 51.83 \\
\hline
\end{tabular}
\end{table}

\paragraph{Results.}
With compensation and allocation controlled,
Table~\ref{tab:mimo_selection} shows that the SURCO
selector achieves the lowest FineWeb-Edu perplexity
and the highest average accuracy. The difference
between the strongest and weakest selector is
1.10 accuracy points, with SURCO exceeding GHOST
by 0.34 points.

\paragraph{Layer-wise allocation.}
Finally, we fix SURCO's state selector and compensation,
and compare KL-guided allocation against uniform
allocation at the same total recurrent-state budget.

\begin{table}[t]
\centering
\caption{Effect of layer-wise state-budget allocation
on Mamba-3 MIMO-1.5B at 50\% state removal.
The state selector and compensation are held fixed.}
\label{tab:mimo_allocation}
\small
\begin{tabular}{lrr}
\hline
Allocation & FW-Edu PPL $\downarrow$
& Avg. $\uparrow$ \\
\hline
Uniform & 11.661 & 52.93 \\
\textbf{KL-guided} & \textbf{11.470} & \textbf{55.01} \\
\hline
\end{tabular}
\end{table}

\paragraph{Results.}
KL-guided allocation improves average accuracy
from 52.93 to 55.01, a gain of 2.08 points,
while reducing FineWeb-Edu perplexity from
11.661 to 11.470.

Together, these ablations indicate that the large
MIMO improvements arise primarily from survivor
compensation and KL-guided layer allocation,
with state selection providing an additional benefit.

\subsubsection{Long-Context Language Modeling and Retrieval}
\label{app:long_context}

\paragraph{Experimental setup.}
We evaluate long-context performance using the released
Mamba-3 MIMO-1.5B checkpoint adapted to a 32K context
length using PG19. We compare SURCO against LAST,
AIRE-Prune, and GHOST without further fine-tuning.

All methods are evaluated at matched state-removal
ratios of 12.5\%, 25\%, 37.5\%, and 50\%, using the
same calibration procedure and pruning budgets.

For language modeling, we report PG19 perplexity
at 32K tokens. For retrieval, we evaluate
single-needle, multi-value, multi-query, and
multi-key NIAH tasks at 1K, 2K, 3K, and 4K contexts.

\begin{table}[t]
\centering
\caption{PG19 perplexity at 32K context length on
Mamba-3 MIMO-1.5B. Lower is better.
The dense checkpoint achieves 16.27 PPL.}
\label{tab:pg19_32k}
\small
\begin{tabular}{lrrrr}
\hline
Removed & SURCO & GHOST & LAST & AIRE-Prune \\
\hline
12.5\% & \textbf{0.20} & 0.39 & 2.90 & 2.92 \\
25\%   & \textbf{0.46} & 1.32 & 3.84 & 6.33 \\
37.5\% & \textbf{1.05} & 3.50 & 6.38 & 8.27 \\
50\%   & \textbf{2.00} & 9.33 & 14.43 & 15.49 \\
\hline
\end{tabular}
\end{table}

\noindent
The entries in Table~\ref{tab:pg19_32k} represent
the increase in perplexity relative to the dense
checkpoint, rather than absolute perplexity.

\begin{table}[t]
\centering
\caption{Single-needle NIAH retrieval accuracy (\%)
at different context lengths on Mamba-3 MIMO-1.5B.
Higher is better.}
\label{tab:long_niah_single}
\small

\begin{tabular}{llrrrr}
\hline
Method & Removed & 1K & 2K & 3K & 4K \\
\hline
Dense & 0\% & 90.7 & 48.7 & 35.3 & 16.7 \\
\hline
SURCO & 37.5\% & 84.7 & 47.3 & 29.3 & 13.3 \\
LAST & 37.5\% & 31.3 & 10.0 & 2.7 & 0.7 \\
AIRE-Prune & 37.5\% & 12.0 & 4.0 & 0.0 & 0.0 \\
GHOST & 37.5\% & 21.3 & 8.7 & 0.7 & 0.7 \\
\hline
SURCO & 50\% & 72.7 & 34.0 & 16.7 & 6.7 \\
LAST & 50\% & 50.7 & 0.0 & 0.0 & 0.0 \\
AIRE-Prune & 50\% & 0.7 & 0.0 & 0.0 & 0.0 \\
GHOST & 50\% & 0.7 & 0.0 & 0.0 & 0.0 \\
\hline
\end{tabular}
\end{table}

\begin{table}[t]
\centering
\caption{Aggregate retrieval accuracy (\%) averaged
over 1K, 2K, 3K, and 4K context lengths.
The multi-task average includes single-needle,
multi-value, multi-query, and multi-key retrieval.}
\label{tab:long_retrieval_avg}
\small
\begin{tabular}{lrrrrr}
\hline
Method & Single & Value & Query & Key & Avg. \\
\hline
Dense & 47.8 & 22.5 & 22.2 & 27.3 & 24.0 \\
\hline
SURCO 12.5\% & 48.5 & 22.5 & 22.0 & 27.7
& \textbf{24.0} \\
SURCO 25\% & 47.2 & 20.0 & 19.6 & 25.7
& \textbf{21.8} \\
SURCO 37.5\% & 43.7 & 12.3 & 13.1 & 19.0
& \textbf{14.8} \\
SURCO 50\% & 32.5 & 6.5 & 7.3 & 12.0
& \textbf{8.6} \\
\hline
GHOST 12.5\% & 39.7 & 18.5 & 18.5 & 21.5 & 19.5 \\
GHOST 25\% & 26.3 & 13.2 & 11.2 & 15.3 & 13.3 \\
GHOST 37.5\% & 7.8 & 4.0 & 3.8 & 6.7 & 4.8 \\
GHOST 50\% & 0.2 & 0.2 & 0.0 & 0.5 & 0.2 \\
\hline
\end{tabular}
\end{table}

\paragraph{Results.}
Table~\ref{tab:pg19_32k} shows that SURCO has
the smallest PG19 perplexity increase at every
evaluated pruning ratio. At 50\% state removal,
SURCO increases perplexity by only 2.00,
compared with 9.33 for GHOST, 14.43 for LAST,
and 15.49 for AIRE-Prune.

Table~\ref{tab:long_niah_single} shows that SURCO
also preserves substantially more retrieval
accuracy at longer contexts. At 37.5\% removal,
SURCO retains 47.3\% single-needle accuracy at
2K context, compared with 10.0\% for LAST,
4.0\% for AIRE-Prune, and 8.7\% for GHOST.

The aggregate results in
Table~\ref{tab:long_retrieval_avg} show that
SURCO consistently retains higher multi-task
retrieval accuracy as pruning becomes more
aggressive. At 37.5\% removal, SURCO achieves
14.8\% multi-task average accuracy, compared
with 4.8\% for GHOST.

These experiments demonstrate that SURCO's
benefits extend beyond short-context language
modeling to longer-context retrieval and
language modeling under matched state budgets.

\subsubsection{Loss Across Token Positions}
\label{app:token_position_loss}

\paragraph{Experimental setup.}
To examine whether pruning errors accumulate at
later token positions, we measure the held-out
FineWeb-Edu loss across token positions on
Mamba-3 SISO-443M at 32K context length.

We report the loss over two token-position
intervals: positions 1,024--1,579 and
21,247--32,768.

\begin{table}[t]
\centering
\caption{Held-out loss across token positions
for Mamba-3 SISO-443M at 32K context length.}
\label{tab:position_loss}
\small
\begin{tabular}{lr}
\hline
Token-position interval & Loss \\
\hline
1,024--1,579 & 3.3583 \\
21,247--32,768 & 3.3203 \\
\hline
\end{tabular}
\end{table}

\paragraph{Results.}
As shown in Table~\ref{tab:position_loss},
the loss does not increase at later token
positions. The later interval has slightly
lower loss than the earlier interval,
suggesting no observable accumulation of
prediction error over the evaluated
32K-token context.

\subsubsection{Pruning-Ratio Sweep}
\label{app:pruning_sweep_additional}

\paragraph{Experimental setup.}
We evaluate SURCO, LAST, AIRE-Prune, and GHOST
on Mamba-3 SISO-443M across recurrent-state
removal ratios from 0\% to 87.5\%.
We report FineWeb-Edu perplexity and LAMBADA
accuracy to characterize performance across
a broader range of pruning budgets.

\begin{table}[t]
\centering
\caption{FineWeb-Edu perplexity across pruning
ratios on Mamba-3 SISO-443M. Lower is better.
NA indicates an unavailable measurement.}
\label{tab:pruning_sweep_ppl}
\small
{
\begin{tabular}{lrrrr}
\hline
Removed & SURCO & LAST & AIRE-Prune & GHOST \\
\hline
0\%    & 13.570 & 13.570 & 13.570 & 13.570 \\
12.5\% & 13.680 & 13.651 & 13.649 & 13.698 \\
25\%   & 13.846 & 13.947 & 13.850 & 14.039 \\
37.5\% & 14.049 & 14.410 & 14.367 & 14.722 \\
50\%   & 14.327 & 15.887 & 15.306 & 18.441 \\
62.5\% & 15.093 & 20.000 & 19.367 & 22.509 \\
75\%   & 18.250 & 27.063 & 30.771 & 29.384 \\
87.5\% & 22.380 & NA & NA & NA \\
\hline
\end{tabular}
}\end{table}

\begin{table}[t]
\centering
\caption{LAMBADA accuracy (\%) across pruning
ratios on Mamba-3 SISO-443M. Higher is better.}
\label{tab:pruning_sweep_lambada}
\small
{
\begin{tabular}{lrrrr}
\hline
Removed & SURCO & LAST & AIRE-Prune & GHOST \\
\hline
0\%    & 43.39 & 43.39 & 43.39 & 43.39 \\
12.5\% & 43.68 & 43.61 & 43.69 & 43.68 \\
25\%   & 42.65 & 42.30 & 42.51 & 34.66 \\
37.5\% & 42.35 & 42.02 & 42.57 & 31.24 \\
50\%   & 40.30 & 35.42 & 33.80 & 17.58 \\
62.5\% & 30.80 & 22.57 & 19.77 & 8.11 \\
75\%   & 17.54 & 11.12 & 7.92 & 3.32 \\
\hline
\end{tabular}
}\end{table}

\paragraph{Results.}
Tables~\ref{tab:pruning_sweep_ppl} and
\ref{tab:pruning_sweep_lambada} demonstrate that
SURCO maintains favorable performance across
a broad range of state-removal budgets.

At 50\% removal, SURCO achieves 14.327
FineWeb-Edu perplexity, compared with
15.887 for LAST, 15.306 for AIRE-Prune,
and 18.441 for GHOST.

The performance gap becomes larger under
more aggressive pruning. At 75\% removal,
SURCO retains 17.54\% LAMBADA accuracy,
compared with 11.12\% for LAST, 7.92\%
for AIRE-Prune, and 3.32\% for GHOST.

SURCO remains evaluable even at 87.5\%
state removal, achieving a FineWeb-Edu
perplexity of 22.380.

These results support the effectiveness
of survivor compensation and budget-aware
state reduction beyond the primary 50\%
operating point used in the main paper.

\subsubsection{Comparison with Mamba-Shedder}
\label{app:mamba_shedder}

\paragraph{Experimental setup.}
We investigate whether SURCO can complement
coarse-grained pruning by combining it with
Mamba-Shedder.

Mamba-Shedder removes entire Mamba blocks,
thereby reducing model parameters and
computation, whereas SURCO reduces recurrent
state dimensions within surviving blocks.
The two approaches therefore operate at
different pruning granularities.

We reproduce Mamba-Shedder's cumulative,
Alpaca-calibrated, PPL-greedy block-removal
procedure and subsequently apply SURCO to
the surviving layers.

We evaluate Mamba-2-780M and Mamba-3
SISO-443M, using uniform allocation and
bfloat16 evaluation.

\paragraph{Accuracy after combined pruning.}
We first evaluate Mamba-2-780M on seven
downstream language-modeling tasks, comparing
Mamba-Shedder alone against configurations
with additional SURCO state pruning.

\begin{table}[t]
\centering
\caption{Average seven-task accuracy (\%) on
Mamba-2-780M after combining Mamba-Shedder
block removal with SURCO state pruning.
Higher is better.}
\label{tab:shedder_accuracy}
\small
\begin{tabular}{lrrr}
\hline
Blocks removed & Shedder only
& + SURCO 25\% & + SURCO 50\% \\
\hline
0 & 51.91 & 50.66 & 49.11 \\
4 & 49.83 & 48.77 & 46.80 \\
8 & 46.20 & 45.55 & 43.13 \\
12 & 42.78 & 42.11 & 40.26 \\
\hline
\end{tabular}
\end{table}

\paragraph{Results.}
Table~\ref{tab:shedder_accuracy} shows that
SURCO can be applied after coarse-grained
block removal while retaining a relatively
consistent additional accuracy cost.

For example, after removing eight blocks,
Mamba-Shedder obtains 46.20\% accuracy.
Adding 25\% SURCO state pruning gives
45.55\%, a decrease of only 0.65 points.

The results indicate that recurrent-state
reduction remains effective after
coarse-grained model compression.

\paragraph{Hardware efficiency.}
We next physically remove Mamba-3 SISO-443M
blocks and materialize SURCO-pruned surviving
layers on a single NVIDIA H100 GPU.

We measure batch-256 throughput and peak
memory, comparing the dense model,
Mamba-Shedder, and the combined configurations.

\begin{table}[t]
\centering
\caption{Batch-256 inference efficiency on
Mamba-3 SISO-443M. Speedup is relative to
the dense model. Lower peak memory is better.}
\label{tab:shedder_hardware}
\small
\begin{tabular}{lrrr}
\hline
Configuration & Avg. & Speedup
& Peak memory \\
 & $\uparrow$ & $\uparrow$ & $\downarrow$ \\
\hline
Dense & 49.99 & 1.00$\times$ & 7.92 GB \\
\hline
Shedder: 4 blocks & 45.57 & 1.20$\times$ & 7.83 GB \\
+ SURCO 25\% & 44.62 & 1.55$\times$ & 5.39 GB \\
+ SURCO 50\% & 43.73 & 1.99$\times$ & 3.97 GB \\
\hline
Shedder: 8 blocks & 40.28 & 1.48$\times$ & 7.22 GB \\
+ SURCO 25\% & 39.72 & 1.92$\times$ & 4.53 GB \\
+ SURCO 50\% & 38.68 & 2.47$\times$ & 3.36 GB \\
\hline
\end{tabular}
\end{table}

\paragraph{Results.}
Table~\ref{tab:shedder_hardware} shows that
combining SURCO with Mamba-Shedder provides
additional inference benefits.

With four blocks removed, adding 50\%
SURCO state pruning increases speedup
from 1.20$\times$ to 1.99$\times$ and
reduces peak memory from 7.83 GB to
3.97 GB.

With eight blocks removed, the combined
configuration achieves a 2.47$\times$
speedup and 3.36 GB peak memory,
compared with 1.48$\times$ and 7.22 GB
for Mamba-Shedder alone.

\paragraph{Matched-state-budget comparison.}
Finally, we compare coarse-grained
block removal and fine-grained
recurrent-state reduction at matched
recurrent-state budgets on Mamba-2-780M.

\begin{table}[t]
\centering
\caption{Matched-state-budget comparison on
Mamba-2-780M. SURCO removes recurrent-state
coordinates, while Mamba-Shedder removes
complete SSM blocks.}
\label{tab:shedder_matched}
\small
\begin{tabular}{lrr}
\hline
State removed & Shedder Avg. & SURCO Avg. \\
\hline
25\% & 48.66 & \textbf{51.68} \\
50\% & 38.65 & \textbf{50.40} \\
\hline
\end{tabular}
\end{table}

\paragraph{Results.}
At 25\% state removal, SURCO achieves
51.68\% average accuracy compared with
48.66\% for Mamba-Shedder.
At 50\% removal, SURCO retains 50.40\%,
compared with 38.65\% for Mamba-Shedder.

These results highlight the benefit of
fine-grained recurrent-state reduction
when preserving model quality at a fixed
state budget is the primary objective.

At the same time, the combined hardware
experiments show that SURCO and
Mamba-Shedder are complementary:
coarse-grained block removal reduces
model computation, while SURCO further
reduces the persistent recurrent state
within surviving blocks.

\paragraph{Summary.}
The additional experiments reinforce
the main findings of SURCO.
Calibration sensitivity is limited across
different dataset sizes and distributions,
and the additional closed-form computations
introduce negligible offline overhead
relative to calibration and allocation.

Controlled MIMO ablations show that
survivor compensation and KL-guided
allocation are the main contributors to
the improvements at aggressive state
removal, while conditional-necessity-based
selection provides further gains.

Long-context evaluations demonstrate
that SURCO preserves language-modeling
and retrieval performance more effectively
than existing state-pruning baselines
under matched budgets.

Finally, the pruning sweeps and
Mamba-Shedder comparisons establish
that SURCO remains useful across a broad
range of recurrent-state budgets and
can complement coarse-grained
model compression.

\endgroup

\end{document}